\documentclass[journal]{IEEEtran}

\usepackage[utf8]{inputenc} %
\usepackage[T1]{fontenc}    %
\usepackage{graphicx} \graphicspath{ {figures/} }
\usepackage{amsmath,amssymb}
\usepackage{times}
\usepackage{algorithmic}
\usepackage[ruled]{algorithm2e}
\usepackage{acronym}
\usepackage{enumitem}
\usepackage{hyperref}
\usepackage{balance}
\usepackage{xspace}
\usepackage{setspace}
\usepackage[skip=3pt,font=small]{subcaption}
\usepackage[skip=3pt,font=small]{caption}
\usepackage[dvipsnames,svgnames,x11names]{xcolor}
\usepackage[capitalise,nameinlink]{cleveref}
\usepackage{booktabs,tabularx,colortbl,multirow,multicol,array,makecell}
\usepackage{capt-of}
\usepackage{pifont}
\usepackage{cite}
\usepackage{listings}
\usepackage{anyfontsize}
\usepackage{tikz}
\usepackage{stfloats}

\makeatletter
\DeclareRobustCommand\onedot{\futurelet\@let@token\@onedot}
\def\@onedot{\ifx\@let@token.\else.\null\fi\xspace}
\def\eg{\emph{e.g}\onedot}

\def\ie{\emph{i.e}\onedot}

\def\vs{\emph{vs}\onedot}

\def\etal{\emph{et al}\onedot}
\makeatother

\DeclareMathOperator*{\argmin}{arg\,min}

\makeatletter
\def\BState{\State\hskip-\ALG@thistlm}
\makeatother

\makeatletter
\renewcommand{\paragraph}{%
  \@startsection{paragraph}{4}%
  {\z@}{0ex \@plus 0ex \@minus 0ex}{-1em}%
  {\hskip\parindent\normalfont\normalsize\bfseries}%
}
\makeatother

\makeatletter
\AtBeginDocument
 {
   \def\ltx@label#1{\cref@label{#1}}%
   \def\label@in@display@noarg#1{\cref@old@label@in@display{#1}}%
\def\label@in@mmeasure@noarg#1{%
    \begingroup%
      \measuring@false%
      \cref@old@label@in@display{#1}%
    \endgroup}%
 } %
\makeatother

\crefname{algorithm}{Alg.}{Algs.}
\Crefname{algocf}{Algorithm}{Algorithms}
\crefname{section}{Sec.}{Secs.}
\Crefname{section}{Section}{Sections}
\crefname{table}{Tab.}{Tabs.}
\Crefname{table}{Table}{Tables}
\crefname{figure}{Fig.}{Figs.}
\crefname{equation}{Eq.}{Eqs.}
\Crefname{equation}{Equation}{Equations}
\Crefname{figure}{Figure}{Figures}

\definecolor{mygray}{gray}{.92}

\acrodef{dof}[DoF]{Degree of Freedom}
\acrodef{vkc}[VKC]{Virtual Kinematic Chain}
\acrodef{tamp}[TAMP]{Task and Motion Planning}
\acrodef{pddl}[PDDL]{Planning Domain Definition Language}
\acrodef{rddl}[RDDL]{Relational Dynamic Influence Diagram Language}
\acrodef{htn}[HTN]{Hierarchical Task Network}
\acrodef{rrt}[RRT]{Rapidly-exploring Random Tree}
\acrodef{ompl}[OMPL]{Open Motion Planning Library}
\acrodef{iws}[IWS]{Iterated Width Search}
\acrodef{bfs}[BFS]{Breadth First Search}
\acrodef{ai}[AI]{Artificial Intelligence}
\acrodef{spt}[SPT]{Scene Parse Tree}
\acrodef{com}[CoM]{Center of Mass}
\acrodef{mcmc}[MCMC]{Markov Chain Monte Carlo}
\acrodef{ged}[GED]{Graph Edit Distance}
\acrodef{ga}[GA]{Genetic Algorithm}
\acrodef{sgd}[SGD]{Stochastic Gradient Descent}
\acrodef{llm}[LLM]{Large Language Model}
\acrodef{cg}[$cg$]{contact graph}
\acrodef{cga}[$cg^+$]{augmented contact graph}
\acrodef{sdf}[SDF]{Signed Distance Field}
\acrodef{minlp}[MINLP]{mixed-integer nonlinear programming}
\acrodef{cmaes}[CMA-ES]{Covariance Matrix Adaptation Evolution Strategy}
\acrodef{dag}[DAG]{Directed Acyclic Graph}
\acrodef{vlm}[VLM]{Vision-Language Model}
\acrodef{akr}[AKR]{Augmented Kinematic Representation}
\acrodef{smmp}[SMMP]{Sequential Mobile Manipulation Planning}
\acrodef{ik}[IK]{Inverse Kinematics}

\hypersetup{pdfborder={0 0 0}}

\IfFileExists{latexml.sty}{\usepackage{latexml}}{\newif\iflatexml}

\begin{document}

\renewcommand{\IEEEtitletopspace}{-3pt}
\title{Task and Motion Planning on Scene Graphs\\for Long-Horizon Object Rearrangement}

\newcommand{\GTAMPcopyright}{\copyright~2026 IEEE. Personal use of this material is permitted. Permission from IEEE must be obtained for all other uses, in any current or future media, including reprinting/republishing this material for advertising or promotional purposes, creating new collective works, for resale or redistribution to servers or lists, or reuse of any copyrighted component of this work in other works.}
\iflatexml
\author{%
  \IEEEauthorblockN{%
    Ziyuan~Jiao\textsuperscript{1,2,*}\quad
    Xin~Liu\textsuperscript{2,\dag}\quad
    Chenxin~Ma\textsuperscript{1,2}\quad
    Hao~Jing\textsuperscript{1,2}\quad
    Hangxin~Liu\textsuperscript{3}}%
  \IEEEauthorblockA{%
    \textsuperscript{1}Beihang~University\quad
    \textsuperscript{2}Beijing~Institute for General Artificial Intelligence\quad
    \textsuperscript{3}Peking~University\\
    \textsuperscript{*}Project~lead\qquad \textsuperscript{\dag}Technical~lead\\
    \href{https://g-tamp.pages.dev/}{https://g-tamp.pages.dev/}\\%
    \\%
    Accepted for publication in \href{https://ieeexplore.ieee.org/document/11862396/}{\textit{IEEE Transactions on Robotics}}.
    DOI:~\href{https://doi.org/10.1109/TRO.2026.3766756}{10.1109/TRO.2026.3766756}.\\
    {\small\GTAMPcopyright}}}
\else
\author{Ziyuan~Jiao$^{1,2,*}$,\quad Xin~Liu$^{2,\dagger}$,\quad Chenxin~Ma$^{1,2}$,\quad Hao~Jing$^{1,2}$,\quad Hangxin~Liu$^{3}$\\[0.2em]
{\normalsize $^1$Beihang University \quad $^2$Beijing Institute for General Artificial Intelligence \quad $^3$Peking University}\\[0.1em]
{\small $^*$Project lead \quad $^\dagger$Technical lead}\\[0.1em]
{\normalsize \href{https://g-tamp.pages.dev/}{\textcolor{magenta}{https://g-tamp.pages.dev/}}}%
\thanks{Accepted for publication in \href{https://ieeexplore.ieee.org/document/11862396/}{\textit{IEEE Transactions on Robotics}}.\par
DOI:~\href{https://doi.org/10.1109/TRO.2026.3766756}{\textcolor{blue!65!black}{10.1109/TRO.2026.3766756}}.}%
}

\IEEEpubid{\parbox[t]{0.91\textwidth}{\centering\footnotesize\color{black!75}%
  \GTAMPcopyright}}
\IEEEaftertitletext{\vspace{-1.7\baselineskip}}
\fi
\maketitle

\begin{abstract}
Conventional Task and Motion Planning (TAMP) frameworks typically rely on flat symbolic representations that decouple high-level reasoning from low-level geometric constraints, causing computationally expensive backtracking in cluttered environments and creating a misalignment between perceptual observations and the scene representation. To address this, we propose G-TAMP, a TAMP framework grounded in the augmented contact graph ($\boldsymbol{cg^+}$): a hierarchical scene representation that explicitly encodes object semantics, geometric attributes, and topological relationships. 
Unlike traditional forward-search methods, G-TAMP adopts a bilevel paradigm: first, the framework synthesizes a physically feasible goal graph from under-specified semantic instructions using a hybrid evolutionary strategy; this effectively prunes the search space by enforcing structural stability and collision constraints a priori. Subsequently, the framework derives an initial action skeleton via Graph Edit Distance (GED) and refines it into an executable motion plan through a constraint-aware topological sort. This process iterates between both levels to achieve an integrated TAMP framework. Extensive simulations demonstrate that G-TAMP scales favorably to complex rearrangement tasks requiring over 30 sequential actions, maintaining efficient planning performance as task complexity increases. Furthermore, real-world experiments validate the system's practical effectiveness. When integrated with a perception module, G-TAMP successfully resolves semantic ambiguities and satisfies complex physical constraints in long-horizon object rearrangement tasks.

\end{abstract}


\setstretch{0.99}

\section{Introduction}\label{sec:introduction}
Task and motion planning (TAMP) lies at the core of enabling autonomous robots to perform complex, long-horizon tasks. A complete TAMP solution must jointly determine what actions to perform (task planning) and how to physically execute them (motion planning)~\cite{garrett2020integrated}. Typically, task planning operates in a discrete symbolic space to sequence high-level actions such as picking, placing, or navigating, whereas motion planning computes continuous, geometry-aware trajectories that ensure each action is physically feasible and safely executed. Task planning requires well-defined state predicates and symbolic representations of actions, while motion planning must satisfy the various constraints and embodiment limitations of the physical robot and environment; their integration is inherently challenging.

\begin{figure}[t!]
    \centering
    \includegraphics[width=0.88\linewidth]{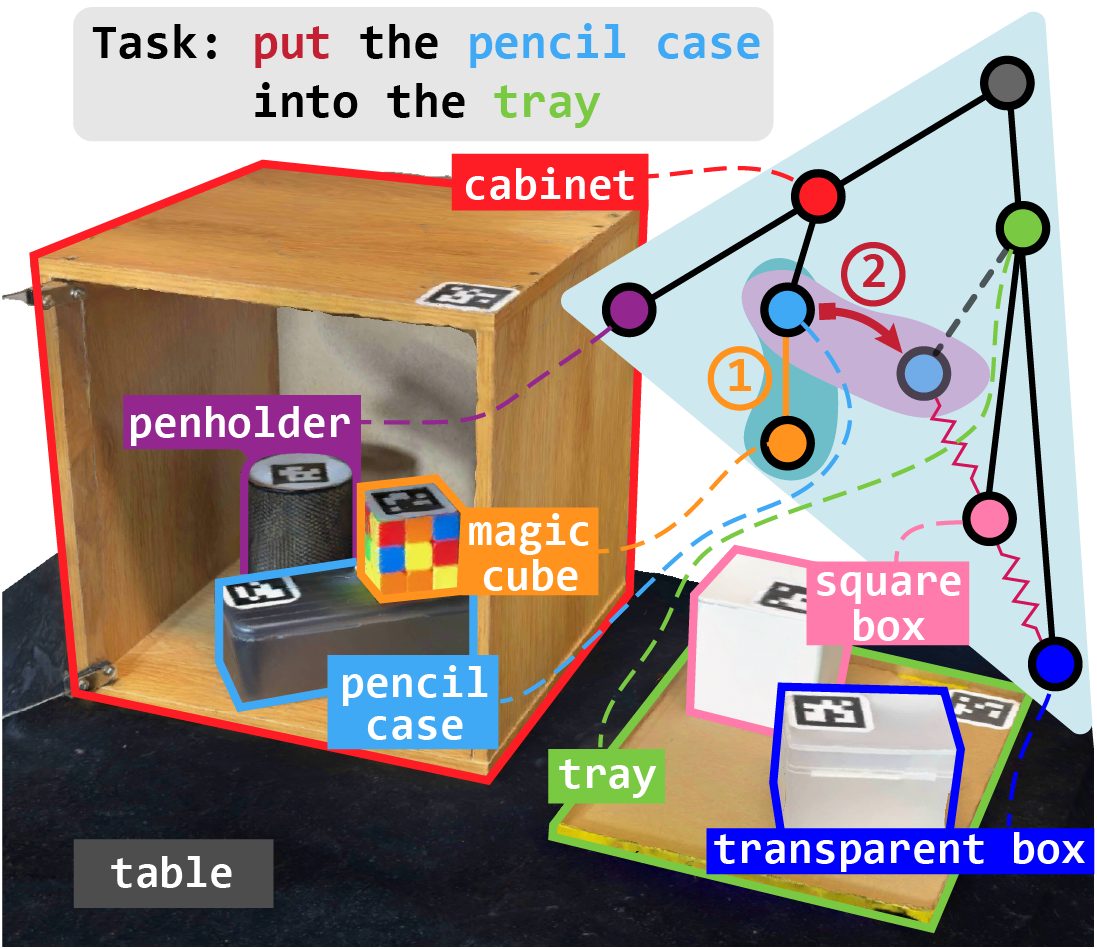}
    \caption{\textbf{Representing environment and task through an \ac{cga}}. \ac{cga} not only effectively captures the scene layout but also intuitively encodes information related to both task domains and motion constraints, which can be used to solve complex task and motion planning problems by applying graph operations to the structure to generate manipulation actions.}   
    \label{fig:motivation}
    \vspace{-16pt}
\end{figure}

In practice, TAMP is commonly addressed through a sequential approach, in which manually defined symbolic representations drive task planning, and candidate action sequences are subsequently validated by a motion planner. If motion planning fails for any step, the system backtracks and searches for alternative task plans. While conceptually straightforward, this reactive loop often leads to excessive backtracking and thus poor computational efficiency, particularly in high-dimensional and cluttered environments. 
Motivated by this persistent disconnect between discrete symbols and continuous trajectories, prior work can be roughly classified into four complementary strategies to better couple task and motion planning:
\IEEEpubidadjcol
\begin{enumerate}[leftmargin=*]
    \item Leverages Large Language Models (LLMs) to extract or infer high-level symbolic task abstractions directly from sensory observations or natural-language instructions~\cite{brohan2023can,han2024interpret,zhi2025closed}, reducing dependence on manually specified symbols;
    \item Introduces procedural samplers, such as PDDLStream~\cite{garrett2020pddlstream} and its extensions~\cite{khodeir2023learning}, which interleave symbolic search with continuous parameter sampling to partially ground symbolic actions in geometry;
    \item Achieves tighter integration by embedding motion feasibility heuristics or geometric predicates directly into task-level reasoning, either through combined optimization frameworks~\cite{srivastava2014combined,toussaint2018differentiable} or LLM-based planning with geometric prompting~\cite{wang2024llm3}, enabling earlier rejection of infeasible plans;
    \item Introduces intermediate representations such as scene kinematics~\cite{jiao2021consolidated}, affordances~\cite{xu2021deep,curtis2022long}, or object-centric features~\cite{cheng2024nodtamp,fang2024dimsam} to constrain the search space and facilitate motion instantiation.
\end{enumerate}

Despite these advances, a common property of existing approaches is that they all operate on a \textit{flat} symbolic domain, where symbols encode task and environment semantics but lack internal structure, hierarchy, or explicit grounding in continuous variables. \cref{fig:motivation} demonstrates a quintessential example. Given the task instruction ``\textit{put the pencil case into the tray}'', the robot must relocate the \texttt{magic cube} and clear space in the \texttt{tray} before fetching and placing the \texttt{pencil case}. Accomplishing this task requires accounting for object dimensions, support and containment relations, and motion-induced constraints. However, in current TAMP frameworks, such constraints are either approximated through heuristics in task planning or deferred to the downstream motion planner, leading to frequent infeasibility, excessive backtracking, and degraded performance in long-horizon tasks. 

Hierarchical environment representations, such as parse graphs and scene graphs~\cite{armeni20193d,rosinol2021kimera,han2022scene,wu2023incremental,hughes2024foundations,rotondi2026scenegraphs}, have a long history in computer vision, where they were primarily developed for scene understanding rather than robot planning or decision making. Scene graphs are particularly appealing because they compactly encode object relationships as edges, while associating geometric and semantic properties with node attributes. As shown in \cref{fig:motivation}, this structured representation naturally captures direct and transitive object dependencies, making it well-suited for reasoning about multi-object interactions. Motivated by these properties, recent work has begun to leverage hierarchical graphs to enhance robot capabilities in navigation~\cite{yin2024sg,patel2025hierarchical} and task planning~\cite{agia2022taskography,jiao2022sequential,gu2024conceptgraphs,herzog2025domain,yan2025dynamic}. However, existing graph-based approaches largely target non-interactive tasks and still underutilize the richer contextual information and structural constraints embedded in these graphs. As a result, they provide limited support for motion feasibility reasoning and thus remain insufficient for closing the gap between task planning and motion planning.

Conducting \ac{tamp} directly on a scene graph introduces three unique challenges. First, \textit{it is unclear how a graphical abstraction of the scene corresponds to robot actions}. To address this, we adopt a contact graph representation~\cite{jiao2022sequential,han2022scene}, which captures the kinematic relationships detected in the scene using 3D vision and is well suited for robot motion planning~\cite{jiao2025integration}. Given the current scene represented as a graph, we construct the goal configuration, which is also represented as a graph, by jointly optimizing graph structure using a genetic algorithm and object poses via stochastic optimization. On this basis, we apply a \ac{ged} algorithm to compute a set of graph edit operations (\eg, inserting and deleting edges, or substituting node attributes) that transform the current graph into the goal graph. Each feasible graph edit naturally corresponds to a robot manipulation action, such as deleting an edge and inserting a new one to represent picking an object and placing it elsewhere, thereby yielding a task plan.

However, the resulting graph edits lack temporal ordering, leading to the second challenge: \textit{how to properly sequence actions to ensure task feasibility}. Many graph edits (\ie, robot actions) are only valid once certain prerequisites are satisfied. For example, as shown in \cref{fig:motivation}, although deleting the edge between the \texttt{cabinet} and the \texttt{pencil case} and inserting one under the \texttt{tray} correctly represents placing the pencil case into the tray, such an operation is infeasible before the cabinet door is opened. To resolve this temporal dependency issue, we augment the graph with predicate-like attributes to constrain feasible operations. These attributes encode task-specific logical conditions, as in conventional task planners, as well as geometric properties naturally defined on graphs. Moreover, the direct and transitive dependencies inherent in the graph structure itself enable efficient reasoning: for instance, relocating the \texttt{pencil case} must occur after relocating the \texttt{magic cube} supported by it, which is naturally captured as a parent–child relation in the graph. By jointly exploiting attribute-based constraints and structural dependencies, we develop a topological sorting algorithm over the \ac{ged} operations on the \acf{cga} that produces a valid sequence of robot actions.

Finally, a third challenge lies in embedding continuous motion parameters into the graph structure so that the computed actions can be instantiated as feasible trajectories. While the above steps yield a valid symbolic action sequence, actual execution must satisfy continuous constraints, including collisions, end-effector grasp feasibility, and motions during manipulation. By tightly grounding \ac{cga} in the environment configuration, such motion constraints can be explicitly formulated and attached to the graph, providing strong guidance to motion planning and enabling informed task-level revisions when motion planning fails. For example, as illustrated in \cref{fig:motivation}, placing the \texttt{pencil case} into the \texttt{tray} requires resolving pairwise collisions among surrounding objects, which in turn induces necessary rearrangement actions. In this way, planning manipulation tasks on \ac{cga} naturally bridges perception, task reasoning, and execution: it organizes scene entities into a structured representation, anticipates action outcomes through graph updates, and continuously validates physical feasibility via embedded geometric information.

Building upon~\cite{jiao2022sequential}, G-TAMP advances this line of research from graph-based task planning to an integrated, robot-level \ac{tamp} framework. This extension goes substantially beyond appending a motion planner to a previously generated symbolic plan. The graph representation is enriched with additional motion-related attributes, allowing graph transitions to be directly evaluated against geometric, kinematic, and motion-level constraints. In addition, the goal-synthesis procedure is extended to jointly reason over discrete support structures and continuous object configurations under transitive stability, containment, and collision constraints. Most importantly, robot-level feasibility results actively influence the task-level search: failures can reject candidate graph states, revise action dependencies, trigger alternative placements, or introduce auxiliary relocation actions. G-TAMP therefore transforms the largely one-directional task-planning pipeline in~\cite{jiao2022sequential} into a feedback-coupled framework in which task reasoning and motion generation jointly construct an executable plan.

We further evaluate G-TAMP on a broad suite of long-horizon object-rearrangement problems. The experiments include controlled comparisons with PDDLStream-based baselines, direct comparisons with the prior graph-based task-planning framework~\cite{jiao2022sequential}, which does not incorporate motion-to-task feedback, and real-world evaluations of the complete system. Across the tested benchmarks, G-TAMP exhibits substantially more favorable empirical scaling than the evaluated sampling-based baselines, with improvements reaching orders of magnitude in several complex settings. The results further show that graph-structured feasibility reasoning improves conventional TAMP baselines, while the complete G-TAMP framework provides additional gains. Real-world experiments demonstrate that the framework can be integrated with perception and natural-language task specifications, adapt plans to incremental scene and task changes, and resolve geometry- and embodiment-induced planning conflicts. Together, these results establish G-TAMP as a substantial methodological and system-level extension of prior graph-based task planning toward executable long-horizon robotic manipulation.

Our key contributions are threefold:
\begin{itemize}[leftmargin=*, noitemsep, nolistsep]
    \item \textbf{A scene graph representation} that organizes geometric properties, spatial relations, affordances, and enriched predicate-like attributes of objects, obtainable from robot perception and \textit{especially designed to support \ac{tamp}} for complex, long-horizon robot object rearrangement tasks.
    \item \textbf{A graph synthesis method} that parses task descriptions into graph structures with associated parameters through a two-stage optimization framework, where graph structures and their geometric parameters are optimized jointly. 
    The method relaxes symbolic task objectives by leveraging \textit{transitive object relations} encoded within the graph, enabling the generation of physically plausible, graph-based task objectives under ambiguous or incomplete task specifications.
    \item \textbf{A task and motion planner} based on the proposed scene graph that derives necessary action sets between the current and goal scene graphs through \ac{ged}, and allows robot-level failures to modify the task-level search and produce executable task-motion plans via direct symbolic and geometric reasoning on the scene graph.
\end{itemize}
Additional experiments, implementation details, and
source code are available at the \href{https://g-tamp.pages.dev/}{project website}.

\section{Related Work}\label{sec:review}
\subsection{Task and Motion Planning (TAMP)}\label{sec:review:tamp}
Standardized planning languages and representations, including \ac{pddl}~\cite{mcdermott1998pddl}, \ac{htn}~\cite{nau2003shop2}, \ac{rddl}~\cite{sanner2010relational}, and behavior trees~\cite{colledanchise2018behavior}, provide structured abstractions for specifying complex high-level planning problems. Building on these representations, well-established planning algorithms and solvers can systematically generate solutions to a broad range of symbolic planning problems~\cite{helmert2006fast,de2008z3,karpas2020automated}.
While symbolic planning excels at expressing high-level abstractions, it cannot capture low-level geometric constraints. To address this, the robotics community has increasingly integrated geometric reasoning into symbolic task planning, enabling motion-level feedback during task planning, framed as \ac{tamp}~\cite{garrett2020integrated}. 
Early approaches bridged them by integrating motion-level constraints into symbolic planners~\cite{kaelbling2011hierarchical,lozano2014constraint,dantam2018incremental,pan2024task}, developing bidirectional interfaces between symbolic and geometric layers~\cite{srivastava2014combined,wang2024llm3}, or abstracting continuous motion spaces into discrete modes~\cite{hauser2011randomized,toussaint2015logic,toussaint2018differentiable,jiao2025integration}. More recent frameworks, such as PDDLStream~\cite{garrett2020pddlstream}, have introduced online sampling techniques to handle continuous variables, pushing \ac{tamp} towards a richer, formalized integration of symbolic and geometric spaces. 

However, scaling \ac{tamp} to long-horizon tasks in complex environments remains an open challenge. Much of the difficulty stems from representational bottlenecks: symbolic predicates abstract away geometric details, while motion-level feasibility checks often require reasoning over rich, continuous spatial relationships among multiple objects. This separation frequently leads to combinatorial inefficiency, as the planner must verify a vast number of geometrically infeasible states. Furthermore, defining the environment solely through symbols or semantic descriptions is tedious and prone to error~\cite{han2024interpret}. 

In this article, we bridge robot perception and TAMP through a unified scene graph representation that integrates symbolic and geometric reasoning. We represent both the perceived and synthesized environment states as graphs, whose differences define an initial action set. By sequencing these actions and validating their feasibility directly over the graph, the framework jointly reasons about symbolic goals, geometric constraints, and relational dependencies in long-horizon manipulation tasks.

\subsection{Scene Representations from Perception}\label{sec:review:representation}
Deriving actionable scene representations from raw perception data is a longstanding goal in robotics. Semantic mapping~\cite{narita2019panopticfusion,grinvald2019volumetric,yan2025dynamic} integrates object segmentation with geometric reconstruction for object pose and 3D bounding box estimation. Complementarily, object-centric SLAM~\cite{mccormac2018fusion++,yang2019cubeslam} maintains instance-level object representations to offer robust object tracking in cluttered scenes. To further enhance robotic scene understanding, physical cues such as support and collision relations have been leveraged~\cite{ni2024phyrecon}. 
To address occlusions or limited sensor perspectives, researchers have also aligned known CAD models to partial observations to reconstruct full object geometry~\cite{gupta2015aligning,dai2017scannet,chen2019holistic++,avetisyan2019scan2cad,han2022scene}. These techniques enrich both the geometric and semantic detail of the reconstructed scene, enabling downstream tasks such as object-level pick and place. 

Nonetheless, designing an effective scene representation for robot planning remains a challenge~\cite{cadena2016past}. Conventional SLAM systems often represent environments using volumetric voxels~\cite{grinvald2019volumetric,mccormac2018fusion++, liu2024manipulability}, sparse landmarks~\cite{yang2019cubeslam}, or surfels~\cite{mccormac2017semanticfusion}, which lack the relational context necessary for manipulation. In contrast, scene graphs explicitly capture hierarchical and relational structures among entities~\cite{chen2019holistic++,armeni20193d,wald2020learning,rosinol2021kimera,han2022scene,hughes2024foundations,rotondi2026scenegraphs}. These methods model spatial relationships such as containment, support, and adjacency, which are critical for contextual understanding. Among them, the work of Han~\etal~\cite{han2022scene} represents a significant step toward integrating scene kinematics into 3D scene graphs. Their work takes real RGB-D input and generates a contact graph, encoding not just geometric and semantic information, but also the kinematics of the scene, allowing the robot to conduct motion planning~\cite{jiao2021consolidated}. However, such representations primarily focus on kinematic information, identifying objects and replacing them with CAD models, while offering limited insight into how a robot might interact with the objects or predict the outcomes of those interactions. This limitation stems from the absence of object-level affordances, such as grasping points~\cite{morlans2024grasp} and containment and support~\cite{deng20213d}, which are essential for enabling the task planning and geometric reasoning required in \ac{tamp}. Extending upon the contact graph, our system enhances its original definition by assigning affordance-aware and predicate-like attributes to objects, enabling the robot to reason about critical physical constraints such as collisions, structural stability, and reachability directly over the graph. This enhanced contact graph representation forms the backbone of our \ac{tamp} framework, supporting integrated symbolic and geometric reasoning.

\subsection{Planning on Graph-based Scene Representations}\label{sec:review:planning}
Recent research has begun exploring the potential of planning over scene graphs. For example, Agia~\etal~\cite{agia2022taskography}, Jiao~\etal~\cite{jiao2022sequential}, and Ray~\etal~\cite{ray2024task} proposed leveraging scene graphs or hierarchical 3D scene graphs to guide robot planning, enabling more flexible and geometry-aware decision-making. Furthermore, some approaches integrate graph-based representations into \ac{llm}-driven planners~\cite{gu2024conceptgraphs,rana2023sayplan,honerkamp2024language,jiang2025roboexp}. However, many of these methods often overlook the crucial feedback loop between symbolic reasoning and motion feasibility that lies at the core of \ac{tamp}, and often focus solely on high-level task plans without addressing low-level, embodiment-specific motion constraints inherent to physical interaction, such as reachability, stability, and other geometric or kinematic constraints.

Another limitation of current planning approaches on scene graphs is their narrow emphasis on 2D or topological relationships, often ignoring 3D geometric reasoning like volumetric occupancy or precise spatial arrangements. Additionally, the combinatorial complexity of large-scale scene graphs poses scalability challenges, especially for transformer-based architectures like \acp{llm}, which struggle to handle long context lengths and continuous spaces~\cite{zhao2024large,kambhampati2024llms,wang2024llm3}. 
As a result, many frameworks fail to capture both the high-level task planning and low-level motion planning that \ac{tamp} aims to address, leaving \ac{tamp} on graph-based representations untapped, which is vital for planning long-horizon manipulation tasks.

In summary, current approaches do not fully exploit the unique potential of graph structures to support \ac{tamp}. Graphs offer intuitive and explicit structural modeling of object relationships, naturally capturing both direct and transitive dependencies. However, how to leverage this structure to jointly reason about symbols, geometric feasibility, and relational constraints in a closed-loop planning process remains an open problem. Answering these problems requires rethinking the role of scene graphs---not just as navigable maps, but as substrates for integrated task and motion planning. Our work establishes scene graphs as a unified representation for integrated task and motion planning. 

\subsection{Other Object Rearrangement Planning Approaches}\label{sec:review:rearrangement}
Object rearrangement planning has been studied under several formulations. 
Classical tabletop rearrangement methods analyze the complexity of transferring objects between prescribed start and goal poses and use dependency graphs to derive manipulation sequences, often under the assumption of overhand grasping~\cite {han2018complexity}. Subsequent work extends this formulation to uniform object rearrangement in constrained planar workspaces, combining monotone primitives with informed non-monotone search~\cite{wang2021uniform}, as well as lazy planning strategies that defer computationally expensive feasibility checks in confined environments~\cite{wang2022lazy}.
Buffer-based approaches address non-monotone rearrangement by reasoning about temporary object placements, including minimizing the number of running buffers or optimizing cost-aware buffer allocation. Representative recent methods include ORLA* and STRAP~\cite{gao2023minimizing,gao2024orla,hu2025strap}. These methods provide effective mechanisms for resolving ordering conflicts, cyclic dependencies, and temporary relocations. Their formulations, however, generally assume that the target arrangement is specified in advance through object poses or support relations, and therefore focus primarily on computing an efficient rearrangement sequence once the goal layout is known.
Recent multi-level rearrangement methods consider richer structural dependencies, for example by inferring construction dependency graphs from initial and target point-cloud observations or by computing stable transitions between specified multi-layer arrangements~\cite{kulshrestha2023structural,xu2023optimal}. Although these approaches extend beyond planar tabletop settings, they typically still assume a known target structure. Moreover, they do not necessarily address the same combination of semantic goal synthesis, stacking and containment relations, grasp and \ac{ik} feasibility, swept-volume collision checking, and online recovery from motion-level failures considered in G-TAMP. We therefore regard these methods as closely related and complementary rather than directly comparable approaches.

\section{Graph Representation and Problem Formulation}
\label{sec:representation}
The scene graph proposed in this work serves as an intermediate representation that encodes both the semantic and geometric information of the environment in a hierarchical structure. This hierarchy primarily captures inter-object contact conditions and kinematic dependencies. Building upon the contact graph~\cite{han2022scene,jiao2022sequential}, we introduce the \acf{cga} to support \ac{tamp}. The \ac{cga} extends the original formulation by incorporating object-level attributes that govern physical feasibility, thereby bridging the gap between 
symbolic task planning and continuous motion planning.

\subsection{Assumptions and Scope}
\label{sec:representation:assumptions}

G-TAMP assumes that an upstream perception system or task-specific prior knowledge provides object instances, approximate poses, and coarse geometric extents for constructing the initial graph. The planner does not assume that CAD models must be given; objects may be represented using geometric primitives or mesh models when available. Nevertheless, the use of known object geometries or CAD models is also becoming increasingly common practice~\cite{wen2024foundationpose,ait2025learning}. Category-level affordances are manually specified and reused across object instances, with unnecessary affordances rejected at the instance level when necessary. Candidate grasps, stable poses, and support regions are treated as external inputs and may be obtained from existing grasp-synthesis and geometric-analysis methods~\cite{goldberg1999part,graspnet2023,morlans2024grasp}. Low-level perception and reconstruction are not the focus of this work. We assume sufficiently reliable object detection, segmentation, pose estimation, and coarse shape estimation, while severe perception failures and highly uncertain physical properties remain outside the present scope. All motion-to-task feedback, backtracking, and auxiliary-action insertion are performed during planning, before physical execution. Changes in the scene or task specification initiate a new planning episode. Execution-time monitoring and recovery are outside the scope of the current implementation.

\subsection{Preliminaries: The Contact Graph}\label{sec:representation:cg}
Following~\cite{han2022scene}, a \acf{cg} is defined as a tuple $(pt, E)$, where $pt=(V, S)$ constitutes a parse tree describing scene entities and their support relations, and $E$ is a set of undirected edges encoding proximal relations (\eg, potential collisions) between objects.

\textbf{Scene entity nodes} encode the basic semantic and geometric properties of objects within the environment. Each node $v_i=\langle o_i, c_i, M_i, B_i \rangle \in V$ represents a physical object and includes a unique instance label $o_i$, a semantic class label $c_i$, a geometry set $M_i = \{m_i^j \mid j = 1, \ldots, |M_i|\}$ consisting of triangular meshes or CAD models, and a 3D bounding box $B_i$. A designated root node $v_r$ represents the entire scene context.

\textbf{Supporting relations} represent how one object is physically supported by another. The set $S$ consists of directed edges $s_{p,c} = \langle (v_p, v_c), \mathbf{p}_{p,c} \rangle$, signifying that a child object $v_c$ is physically supported by a parent $v_p$. This relation is parameterized by the relative pose $\mathbf{p}_{p,c} \in SE(3)$ of $v_c$ with respect to $v_p$, constrained by surface contact stability.

\textbf{Proximal relations} capture spatial proximity between objects not in a direct support relationship. These edges enforce geometric feasibility by precluding interpenetration. We define the feasibility condition using the signed distance function:
\begin{equation}
    \mathrm{sd}(m_i, m_j) > 0, \quad \forall (m_i, m_j) \in \mathcal{M}, i \ne j
    \label{eqn:geom_feasible}
\end{equation}
where $\mathcal{M}$ is the set of mesh pairs requiring a collision check.

\begin{figure}[t!]
    \centering
    \includegraphics[width=1\linewidth]{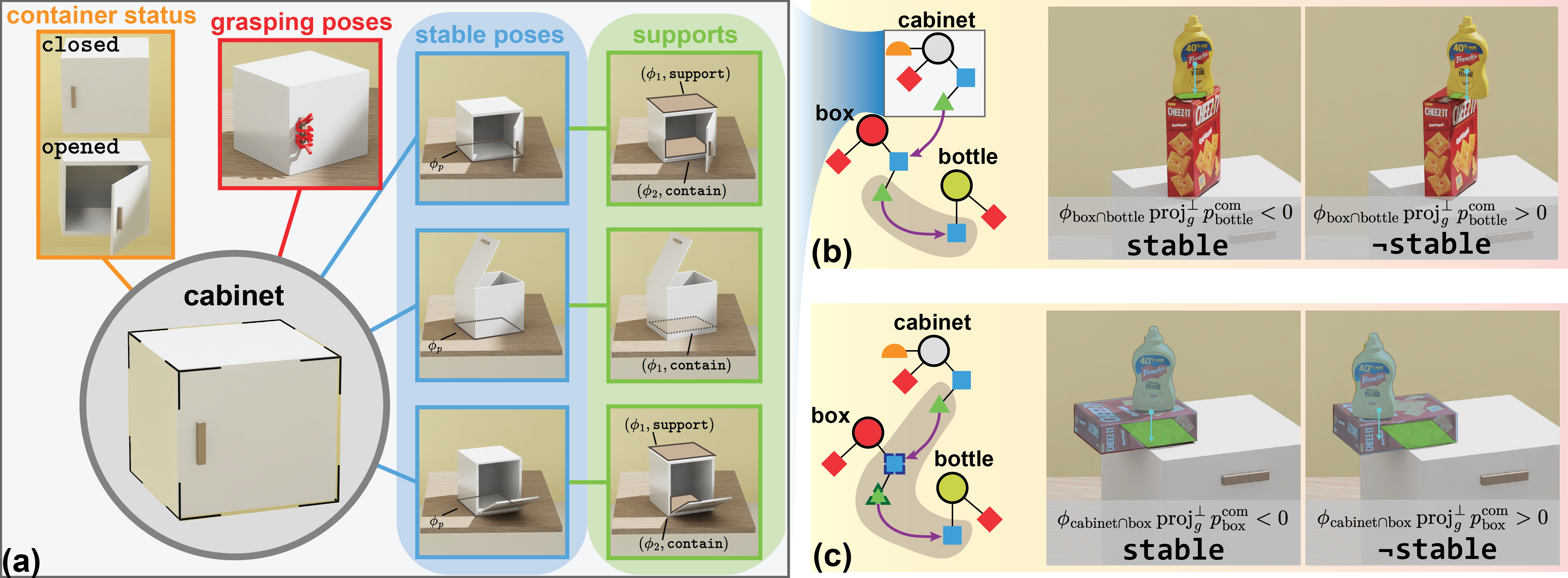}
    \caption{\textbf{The $\boldsymbol{cg^+}$ representation.} (a) Illustration of four affordance attributes encoded in the \ac{cga} for a cabinet. (b) Local stability verification for a bottle placed on a box. (c) Verification of \emph{structural stability} for the box supported by the cabinet. Notably, the stability of the box-cabinet relation depends on the \textit{aggregate \ac{com}} of the box and its descendants.} 
    \vspace{-16pt}
    \label{fig:graph}
\end{figure}

\subsection{Affordance Definition in the Augmented Contact Graph}\label{sec:representation:acg}
While the standard \ac{cg} captures the kinematic structures of a scene, it lacks the object-level affordance information required to reason about physical feasibility during \ac{tamp}. To address this, we extend the representation to the \acf{cga}, denoted as a tuple $\mathcal{G} = (pt, E, A)$. Here, $A = \{A_i\}_{i=1}^{|V|}$ represents the set of affordance attributes associated with each node $v_i \in V$. These attributes capture semantic and geometric properties of scene entities, allowing the planner to infer action feasibility and anticipate physical outcomes.

In this paper, we focus on modeling object affordances relevant to object rearrangement tasks. Such tasks are characterized by strict physical constraints---specifically stability, collision, and containment. 
To support feasibility reasoning, each object node $v_i$ is further annotated with a tuple of object attributes $A_i=(a_i^p,a_i^s,a_i^c,a_i^o)$, as illustrated in \cref{fig:graph}(a).
Their definitions are provided below:

\subsubsection{Stable Poses (\texorpdfstring{$a^p$}{})}
The stable pose attribute, denoted as $a^p = \{ \phi_k \}_{k=1}^{N_p}$, represents a finite set of candidate contact surfaces. Each $\phi_k$ is modeled as a convex 2D region that defines a valid interface where the object can stably rest upon (be supported by) the environment. Here, $N_p$ indicates the total number of feasible stable surfaces associated with node $v$. The surface $\phi_p(\cdot)\in a^p$ is modeled as a 2D level set $\Omega_p$ with a closed boundary $\partial\Omega_p$ and is realized as a 2D \acf{sdf} $\phi_p:\mathbb{R}^2\rightarrow\mathbb{R}$~\cite{osher2004level}:
\begin{equation}
    \phi_p(\mathbf{x}) \begin{cases} 
    < 0, & \text{if } \mathbf{x} \text{ lies inside the region, $\Omega_p^-$}, \\
    = 0, & \text{if } \mathbf{x} \text{ lies on the boundary, $\partial\Omega_p$}, \\
    > 0, & \text{if } \mathbf{x} \text{ lies outside the region, $\Omega_p^+$}.
    \end{cases}
\end{equation}
When an object adopts a stable pose, its local $z$-axis is aligned against gravity, and the geometry rests on $\Omega_p$ without penetration, following~\cite{goldberg1999part}.

\subsubsection{Supports (\texorpdfstring{$a^s$}{})}
The support attribute $a^s$ characterizes the surfaces of an object capable of supporting descendants. The availability of a support surface is conditional on the object's current stable pose $a^p$. Formally, $a^s$ is a set of tuples $\{(\phi_s, \kappa_s)\}_{s=1}^{N_s}$, where $\phi_s$ is the SDF of the candidate support region and $\kappa_s \in \{\mathtt{support}, \mathtt{contain}, \mathtt{none}\}$ denotes the functional role:

\begin{itemize}[leftmargin=*]
    \item \textbf{\texttt{support}:} Specifies that the surface allows stable placement of a child object. 
    We evaluate support stability using a geometry-based quasi-static criterion. A support relation $s_{p,c}$ is considered stable if the projected combined \ac{com} of the child object $v_c$ and all objects supported above it lies within the corresponding support region. 
    Let $\phi_{p \cap c}$ denote the signed distance function of the intersection between the parent's support surface $\phi_s$ and the child's contact surface $\phi_p$. The stability condition is:
    \begin{equation}
        \phi_{p \cap c}\left(\text{proj}^\perp_g\, \mathbf{p}_c^{\text{com}}\right) < 0 \iff \mathtt{stable}(s_{p,c}), 
        \label{eqn:support}
    \end{equation}
    where $\text{proj}^\perp_g(\cdot)$ is the orthogonal projection onto the contact plane along the gravity vector $\mathit{g}$. 
    If $\phi_{p \cap c} > 0$, the gravitational moment is unbalanced, rendering the relation unstable (see \cref{fig:graph}(b)(c)).

    \item \textbf{\texttt{contain}:} Imposes a stricter geometric condition requiring that the child's entire subtree be spatially enclosed by the parent. The validity condition is:
    \begin{equation}
      \bigcup_{v_k \in st(v_c)} B_k \subseteq B_p \iff \mathtt{contain}(s_{p,c}), 
      \label{eqn:contain}
    \end{equation}
    where $st(v_c)$ denotes the subtree rooted at $v_c$, and $B_k$ represents the axis-aligned bounding box of node $v_k$.
    
    \item \textbf{\texttt{none}:} Indicates surfaces that are explicitly excluded from geometric interactions, typically due to insufficient surface area or non-functional geometry.
\end{itemize}

\subsubsection{Container Status (\texorpdfstring{$a^c$}{})}
The container status attribute $a^c \in \{\mathtt{closed}, \mathtt{opened}\}$ is a semantic binary state applicable to containers. It governs the accessibility of the subgraph connected via $\mathtt{contain}$ relations. If $a^c = \mathtt{closed}$, any nodes in the contained subtree cannot be manipulated until the state transitions to $\mathtt{opened}$.

\subsubsection{Grasping Poses (\texorpdfstring{$a^o$}{})}
The grasping attribute $a^o = \{{}^{e}T_o\}_{o=1}^{N_g} \subset SE(3)$ is a discrete set of feasible transforms from the end-effector frame to the object frame. These poses serve as valid goal configurations for the motion planner and define the kinematic constraints for picking actions.

\subsection{Extended Edge Definitions and Transitivity}\label{sec:representation:edge}
By annotating each node $v_i$ with the attribute tuple $A_i = (a_i^p, a_i^s, a_i^c, a_i^o)$, which comprises stable poses, supports, container states, and grasping poses, we enable an extended edge definition that grounds semantic relations in physical parameters.
We define an \emph{augmented support relation} between a parent node $v_p$ and a child node $v_c$ as the tuple:
\begin{align}
s^+_{p,c} \triangleq \langle t_{p,c}, \mathbf{p}^t_{p,c} \rangle.
\end{align}
Here, the discrete component $t_{p,c} = (a_p^s, a_c^p) \in \mathcal{T}_{p,c}$ represents a selected \textit{affordance pair}, where $\mathcal{T}_{p,c}$ is the set of all admissible pairings of the parent's supporting attribute and the child's stable poses. For example, placing a box on a table yields six possible pairs if the table has only a top supporting surface and the box can rest on any of its six faces.
The continuous component $\mathbf{p}^t_{p,c} \in \mathcal{P}_{p,c}^t \subseteq \mathbb{R}^{D^t_{p,c}}$ specifies the relative pose of $v_c$ with respect to $v_p$, constrained to the manifold $\mathcal{P}_{p,c}^t$ dictated by the chosen affordance pair (\eg, a 3-DoF manifold for planar sliding). An object may expose multiple supports (\eg, the top, bottom, or sides of a box), each enabling different interaction types such as support or containment. This flexibility facilitates composable, multi-purpose interactions---for instance, one surface may be used to support another object while a different surface enables containment.

To enable high-level spatial reasoning over the graph hierarchy, we formalize transitive relationships for structural stability and containment. Let $\mathcal{S}^+ = \langle s^+_{v_0, v_1}, \dots, s^+_{v_{k-1}, v_k} \rangle$ denote a path of augmented edges. We define the transitive relations $\mathtt{above}$ and $\mathtt{in}$ as follows:
\begin{align}
    \bigwedge\nolimits_{j=0}^{k-1} \!\mathtt{stable}(s^+_{j, j+1}) 
    \implies &\!\mathtt{above}(v_k, v_0), \label{eqn:trans_above} \\
    \mathtt{contain}(s^+_{0, 1}) \land \!\bigwedge\nolimits_{j=1}^{k-1} \!\mathtt{stable}(s^+_{j, j+1}) 
    &\implies \!\mathtt{in}(v_k, v_0). \label{eqn:trans_in}
\end{align}
\cref{eqn:trans_above} implies that if a chain of stable support relations exists, the descendant is physically located $\mathtt{above}$ the ancestor. Similarly, \cref{eqn:trans_in} establishes transitive containment: if a parent contains its child node, all subsequent stable descendants of that child are implicitly considered $\mathtt{in}$ the parent. These definitions allow the planner to reason about composite structures (\eg, a stack of plates inside a cupboard) without requiring the graph to encode every pairwise spatial relationship explicitly. This mechanism functions analogously to \emph{derived} predicates in \ac{pddl}, allowing for a compact state representation. However, enforcing these transitive constraints in discrete-continuous hybrid search spaces during graph generation is non-trivial; we address the synthesis of valid graph structures satisfying these properties in \cref{sec:goal}.

\subsection{Graph-based TAMP Formulation}
\label{sec:representation:problem}
We formally define the \ac{tamp} problem as a search over the hybrid space of scene graphs and robot configurations.

\textbf{Task Planning Domain:} 
The discrete-continuous state of the environment is represented by the $cg^+ \in \mathcal{G}$. The state space $\mathcal{G}$ is defined as the set of all structurally valid graphs formed by the union of node attributes and feasible edge parameters:
\begin{equation}
\mathcal{G} \subset \prod_{v_i \in V} (\mathcal{A}_i^p \times \mathcal{A}_i^s \times \mathcal{A}_i^c) \times \bigcup_{e \in E} \mathbb{R}^{D_e}.
\end{equation}
Transitions between states are governed by a set of graph edit operations $\mathcal{E} \subseteq \mathcal{G} \times \mathcal{G}$. A transition $e = \langle cg^+, {cg^+}' \rangle \in \mathcal{E}$ corresponds to logical actions (\eg, $\mathtt{pick}$, $\mathtt{place}$, $\mathtt{open}$, $\mathtt{close}$) that modify the graph topology or node attributes. A transition is valid only if it satisfies both logical preconditions and physical constraints.

The task planning objective is to find a sequence of transitions $e_{1:N}$ that transforms the initial state $cg^+_\text{init}$ into a state lying within the goal region $\mathcal{G}_\text{goal} \subset \mathcal{G}$. Unlike definitions that target a unique state, $\mathcal{G}_\text{goal}$ represents a subspace of graphs satisfying a set of high-level semantic and low-level physical constraints. This formulation also exploits the transitive properties of the extended edge definitions; for instance, a mug stably resting on an object that is itself contained in the cabinet is considered ``in'' the cabinet, as formalized by \cref{eqn:trans_in}. 

\textbf{Motion Planning Domain:}
The robot's kinematics are defined in a configuration space $\mathcal{C} \subset \mathbb{R}^d$, with $\mathcal{C}_{\text{free}}$ denoting the collision-free subset. A motion plan is a continuous trajectory $Q : [0, 1] \to \mathcal{C}_{\text{free}}$, where $Q(0) = \mathbf{q}_{\text{start}}$ and $Q(1) = \mathbf{q}_{\text{end}}$.
Motion planning serves as the feasibility oracle for task planning: a symbolic transition $e \in \mathcal{E}$ is executable if and only if there exists a collision-free trajectory $Q_e$ that realizes the geometric change implied by $e$. %

\textbf{The \ac{tamp} Problem:}
We define a valid \ac{tamp} solution as a sequence of action-trajectory pairs, $\mathbf{\Pi} = \langle (e_1, Q_1), \dots, (e_N, Q_N) \rangle$, such that:
\begin{enumerate}[leftmargin=*]
\item Sequence $e_{1:N}$ transforms $cg^+_\text{init}$ to a state $cg^+_{\text{goal}} \in \mathcal{G}_\text{goal}$.
\item Trajectory $Q_i$ is collision-free and kinematically valid.
\item The terminal configuration of $Q_i$ matches the initial configuration of $Q_{i+1}$ (\ie, continuity between actions).
\item The geometric effects of $Q_i$ are consistent with the symbolic transition $e_i$.
\end{enumerate}

\textbf{Proposed Approach:}
As the proposed graph-based scene representation \ac{cga} is not compatible with traditional off-the-shelf symbolic planners commonly used in classical \ac{tamp} approaches, we further develop a bilevel \ac{tamp} approach that works with \ac{cga}. 
First, we \textit{synthesize a goal graph} $cg^+_{\text{goal}} \in \mathcal{G}_\text{goal}$ through two-stage optimization, jointly optimizing graph structure and edge parameters for structural physical feasibility (\cref{sec:goal}). 
Second, we compute the minimal \acf{ged} between the current and goal graphs to derive symbolic actions, which are subsequently grounded into a feasible task and motion plan $\mathbf{\Pi}$ (\cref{sec:planning}).

\section{Goal Graph Synthesis}\label{sec:goal} 
Goal graph synthesis translates a partial, high-level task objective into a \emph{physically feasible} and \emph{task-consistent} \ac{cga}. This requires searching over a hybrid space of discrete support topologies and continuous edge parameters while satisfying stability, collision, and task-specific relational constraints.

\subsection{Problem Statement}\label{sec:goal:problem}
The synthesis problem begins with a task objective specifying desired semantic relationships among a subset of scene objects. Such objectives are typically derived from high-level human instructions, which may describe how certain objects should be arranged or related, without necessarily prescribing a complete and explicit configuration for the entire scene.  
Formally, let $V_t \subseteq V$ denote the subset of nodes referenced in the task. The objective is encoded as a set of relational constraints $R_t = \{\langle (v_a, v_b), \kappa \rangle\}$, where each tuple specifies a required relation $\kappa \in \mathcal{K}$ (\eg, $\mathtt{stable}$, $\mathtt{contain}$, $\mathtt{above}$, $\mathtt{in}$) between objects $v_a, v_b \in V_t$. These relations may additionally impose bounds on the feasible parameter space of the corresponding edges.
The goal of the synthesis algorithm is to expand these partial specifications into a fully defined \ac{cga} that: i)~includes all objects in $V$, ii)~strictly satisfies the constraints in $R_t$, and iii)~assigns consistent parent-child relations and relative poses to all remaining objects. This process treats the task objective as semantic guidance to the synthesis, allowing the algorithm to autonomously infer the necessary supporting and proximal relations required to achieve a globally stable and collision-free environment.

\subsection{Problem Formulation}\label{sec:goal:formulation}
We formulate the graph synthesis as a constrained optimization problem. The root node $v_r$ represents the static environment and remains fixed. For each ordered pair $(v_i,v_j)$ with $i \neq j$, let $\mathcal{T}_{i,j}$ denote the set of admissible attribute pairs defining the interaction type (as defined in \cref{sec:representation:edge}). Each attribute $t \in \mathcal{T}_{i,j}$ determines the interaction type label $\rho(t)$ and the associated continuous parameter domain $\mathcal{P}_{i,j}^t \subseteq \mathbb{R}^{D_{i,j}^t}$.

We define the problem over two sets of decision variables:
\begin{itemize}[leftmargin=*,noitemsep]
\item $x_{i,j}^t \in \{0,1\}$ is a binary variable indicating whether an edge $s^+_{i,j}$ with attribute $t$ exists in the graph.
\item $\mathbf{p}^t_{i,j} \in \mathcal{P}_{i,j}^t$ represents the relative pose of $v_j$ with respect to $v_i$ under attribute $t$.
\end{itemize}

The optimization objective minimizes a composite cost comprising structure and geometric penalties:
\begin{align}
\min_{\{x_{i,j}^t,\,\mathbf{p}^t_{i,j}\}} \quad
& \sum_{i\neq j}\ \sum_{t\in \mathcal{T}_{i,j}} c_{i,j}^t\, x_{i,j}^t
+ \sum_{i\neq j} g_{i,j}(\mathbf{p}^t_{i,j}),
\label{eq:obj}
\end{align}
where $c_{i,j}^t$ represents the cost of selecting a specific edge type, and $g_{i,j}(\cdot)$ penalizes deviations from preferred geometric configurations (\eg, enforcing centered placements or deviations from preferred poses).

The optimization is subject to constraints:
\begin{align}
& \sum_{i\neq j}\ \sum_{t\in \mathcal{T}_{i,j}} x_{i,j}^t = |V|-1, \label{eq:tree-size}\\
& \sum_{i\neq j}\ \sum_{t\in \mathcal{T}_{i,j}} x_{i,j}^t = 1,\quad \forall j\neq r, \label{eq:unique-parent}\\
& x_{i,j}^t = 1 \implies \mathtt{stable}(s^+_{i,j}) \lor \mathtt{contain}(s^+_{i,j}), \label{eq:phys-feas}\\
& \mathrm{sd}(m_u,m_v) > 0,\quad \forall (m_u,m_v)\in \mathcal{M}, \label{eq:collision}\\
& \forall \langle(v_i,v_j),\kappa\rangle \in R_t, \quad \mathtt{Satisfies}(v_i, v_j, \kappa), \label{eq:task}\\
& x_{i,j}^t \in \{0,1\}, \quad \mathbf{p}_{i,j}^t \in \mathcal{P}_{i,j}^t. \label{eq:domains}
\end{align}
\cref{eq:tree-size,eq:unique-parent} enforce the graph topology to be a valid tree rooted at $v_r$, ensuring every object has exactly one parent. \cref{eq:phys-feas} requires that active edges satisfy structural stability or containment conditions. \cref{eq:collision} guarantees a collision-free configuration across all collision pairs $\mathcal{M}$. \cref{eq:task} enforces the high-level task-specific semantic requirements.

This formulation is essentially a \ac{minlp} problem, characterized by the coupling of combinatorial discrete choices with nonlinear geometric constraints. 
Following Jiao et al.~\cite{jiao2022sequential},
we decompose the problem into a two-stage hybrid optimization scheme:
\begin{enumerate}[leftmargin=*]
\item \textbf{Structure Search:} A \ac{ga} explores the discrete space of tree topologies $\{x_{i,j}^t\}$, optimizing for structural validity and task compliance; see \cref{sec:goal:structure}.
\item \textbf{Parameter Optimization:} For a fixed structure, an optimizer refines $\{\mathbf{p}^t_{i,j}\}$ to satisfy geometric constraints; see \cref{sec:goal:find_pose}.
\end{enumerate}
This decomposition leverages the global search capabilities of evolutionary algorithms for topology synthesis while enabling efficient local optimization. \cref{fig:graph_structure} illustrates the resulting two-stage graph synthesis pipeline.

\subsection{Stage 1: Structure Search}\label{sec:goal:structure}
Exhaustive enumeration of tree structures is combinatorially prohibitive. Following the GA-based supporting-structure synthesis of Jiao et al.~\cite{jiao2022sequential}, and inspired by symbolic
regression~\cite{koza1994genetic}, we adopt a GA-based strategy for discrete goal-graph structure search.
The search space is restricted to the binary variables $\{x_{i,j}^t\}$ representing parent-child-attribute assignments. Each individual in the population represents a candidate graph topology satisfying the structural constraints \cref{eq:tree-size,eq:unique-parent,eq:task}. We evolve the population using custom $\mathtt{Crossover}$ and $\mathtt{Mutation}$ operators designed to preserve tree validity; see \cref{fig:graph_structure}(b) for an illustration.

\textbf{\texttt{Crossover}:} This operator promotes structural diversity by recombining subtrees. Given a node $v_j$ in a candidate graph, we detach the subtree rooted at $v_j$ (by setting $x_{i,j}^t=0$) and reattach it to a new parent $v_{i'}$ (setting $x_{i',j}^{t'}=1$). This operation is permitted only if $v_{i'}$ is not a descendant of $v_j$, thereby preventing cycles.

\textbf{\texttt{Mutation}:} This operator explores alternative attribute pairs. For an active edge $x_{i,j}^t=1$, we substitute the attribute $t$ with a different admissible attribute $t' \in \mathcal{T}_{i,j}$, setting $x_{i,j}^{t}=0$ and $x_{i,j}^{t'}=1$. This allows the algorithm to switch between different support surfaces or semantic roles (\eg, from $\mathtt{support}$ to $\mathtt{contain}$) without changing the connectivity.

\textbf{Fitness Function:} 
The quality of a candidate structure is evaluated via a fitness function $\mathcal{F}$ that penalizes physical infeasibility and task violations:
\begin{equation}
\resizebox{0.85\hsize}{!}{$ %
\mathcal{F} = \sum_{t_{i,j}} \max\left(\frac{\text{Area}(\phi_{i\cap j})}{\text{Area}(\phi_i)} - \theta, 0\right) + \sum_{\gamma \in R_t} \mathbb{I}\left[\neg \mathtt{Sat}(\gamma)\right].
$}
\label{eqn:fitness}
\end{equation}
The first term penalizes overcrowding: if the ratio of the projected contact area $\phi_{i \cap j}$ to the available parent surface area $\phi_i$ exceeds a threshold $\theta$, a penalty is incurred. The second term counts the number of unsatisfied task constraints in $R_t$. Intuitively, a lower $\mathcal{F}$ corresponds to more desirable structures. Candidate graphs with small area-overlap penalties and no task violations are favored, while configurations that overuse supporting surfaces or break task semantics are down-weighted in the evolutionary process. 

\subsection{Stage 2: Parameter Optimization}\label{sec:goal:find_pose}

Once the discrete graph topology $\{x_{i,j}^t\}$ is fixed, the second stage optimizes the continuous edge parameters $\{\mathbf{p}^t_{i,j}\}$ to satisfy physical feasibility constraints \cref{eq:phys-feas,eq:collision}. We solve this optimization locally for each parent node $v_p$ and its set of children $\mathcal{V}_{p,c} = \{v_c \mid x_{p,c}^t = 1\}$. To ensure robust feasibility for the entire cluster, we define the optimization metrics based on the worst-case constraints: the maximum penetration depth and the minimum stability overlap.

\textbf{Collision Term:} 
We define $d$ as the maximum penetration depth observed between any child $v_c \in \mathcal{V}_{p,c}$ and any other node in the scene $v_k \in V \setminus \{v_c\}$ (\ie, static obstacles):
\begin{equation}
d = \max_{v_c \in \mathcal{V}_{p,c}} \left( \max_{v_k \in V \setminus \{v_c\}} \text{pen}(v_c, v_k) \right),
\end{equation}
where $\text{pen}(\cdot, \cdot)$ denotes the penetration depth (positive for collision, zero otherwise). The associated collision cost $\text{col}(d)$ is defined as a piecewise barrier function:
\begin{align}
\text{col}(d) =
\begin{cases}
0, & d = 0, \\
0.5 + 0.5 \left(d/C_{\text{L}}\right)^{0.2}, & 0 < d \leq C_{\text{L}}, \\
1 + \frac{d - C_{\text{L}}}{C_{\text{H}} - C_{\text{L}}}, & C_{\text{L}} < d \leq C_{\text{H}}, \\
2d/C_{\text{H}}, & d > C_{\text{H}}.
\end{cases}
\end{align}

\textbf{Stability Term:} 
We define $r$ as the minimum contact overlap ratio among all active support relations in the cluster. 
The stability cost $\text{sta}(r, d)$ ensures sufficient support area while accounting for penetration state:
\begin{align}
\text{sta}(r,d) =
\begin{cases}
\frac{1}{2} \left( \frac{1-r}{0.5} \right)^{\alpha_1}, & r > 0.5, \ d > C_{\text{L}}, \\
\frac{1}{2} \left( \frac{1-r}{0.5} \right)^{\alpha_2}, & r > 0.5, \ 0 \le d \leq C_{\text{L}}, \\
1-r, & r \leq 0.5.
\end{cases}
\end{align}

\textbf{Objective Function:} 
The optimization problem for the local cluster minimizes the combined cost of the worst-case geometric violations:
\begin{equation}
\min_{\{\mathbf{p}^t_{p,c} \mid v_c \in \mathcal{V}_{p,c}\}} \Big( \text{col}(d) + \text{sta}(r, d) \Big).
\label{eq:pose_cost}
\end{equation}
This min-max formulation ensures that the optimizer prioritizes resolving the most critical collision or the weakest support link within the substructure.

\begin{algorithm}[t!]
\scriptsize
\LinesNumbered
\caption{\textsc{OptimizeScene}}
\label{alg:pose_opt}

\SetKwInOut{Input}{Input}
\SetKwInOut{Output}{Output}

\Input{Candidate graph topology $\hat{cg}^+ = (pt, E, A)$}
\Output{Optimized graph $cg^+_{\text{goal}}$, Boolean \texttt{success}}

$D_{\max} \leftarrow \textsc{GetMaxDepth}(\hat{cg}^+)$\;

\For{$d \leftarrow 0$ \KwTo $D_{\max}-1$}{
$\mathcal{V}_d \leftarrow \{ v \in V \mid \textsc{Depth}(v) = d \}$\;

\ForEach{parent node $v_p \in \mathcal{V}_d$}{
    $\mathcal{V}_{p,c} \leftarrow \{ (v_c, t) \mid \exists s^+_{p,c} = \langle t, \mathbf{p} \rangle \in S^+ \}$\;
    
    \If{$\mathcal{V}_{p,c} \neq \varnothing$}{
        $\mathbf{X} \leftarrow \{ \mathbf{p}^t_{p,c} \mid (v_c, t) \in \mathcal{V}_{p,c} \}$\;
        
        $d_{\max}(\mathbf{X}) \leftarrow \max_{v_c \in \mathcal{V}_{p,c}} (\max_{v_k \neq v_c} \text{pen}(v_c, v_k))$\;
        $r_{\min}(\mathbf{X}) \leftarrow \min_{v_c \in \mathcal{V}_{p,c}} \text{overlap}(v_p, v_c)$\;
        
        $\mathbf{X}^* \leftarrow \argmin_{\mathbf{X}} \Big( \text{col}(d_{\max}(\mathbf{X})) + \text{sta}(r_{\min}(\mathbf{X}), d_{\max}(\mathbf{X})) \Big)$\;
        
        \ForEach{$(v_c, t) \in \mathcal{V}_{p,c}$}{
            Update $s^+_{p,c}$ in $\hat{cg}^+$ with $\mathbf{p}^{t*}_{p,c} \in \mathbf{X}^*$\;
        }
    }
}

}

\texttt{is\_stable} $\leftarrow \bigwedge_{s^+_{p,c} \in S^+} \left( \mathtt{stable}(s^+_{p,c}) \lor \mathtt{contain}(s^+_{p,c}) \right)$\;
\texttt{is\_safe} $\leftarrow \bigwedge_{(m_u, m_v) \in \mathcal{M}} \left( \mathrm{sd}(m_u, m_v) > 0 \right)$\;

\eIf{\texttt{is\_stable} $\land$ \texttt{is\_safe}}{
    \Return $\hat{cg}^+, \text{True}$\;
}{
    \Return $\varnothing, \text{False}$\;
}
\end{algorithm}

\begin{figure*}[t!]
    \centering
    \includegraphics[width=0.9\linewidth]{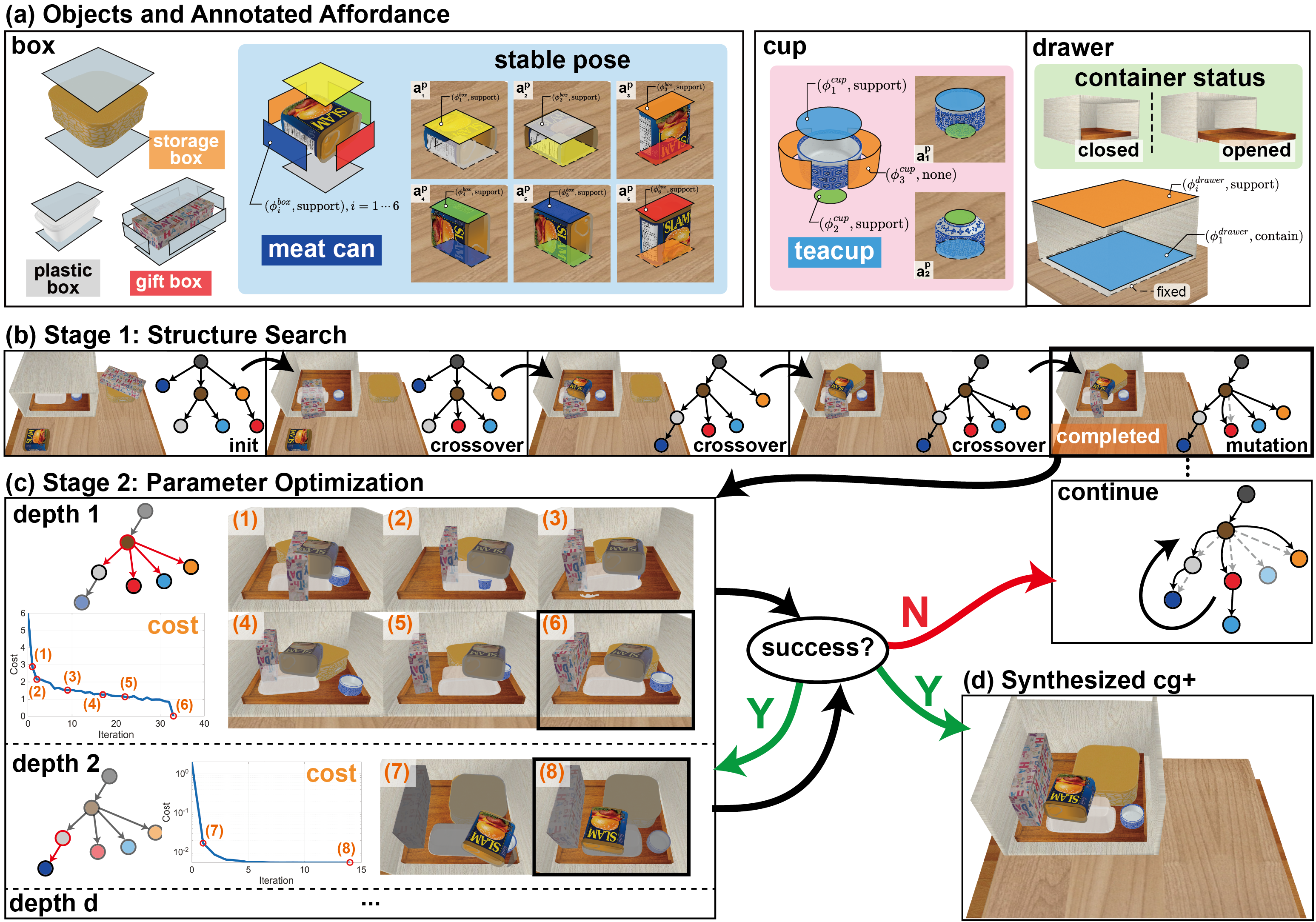}
    \caption{\textbf{An example graph synthesis pipeline.} The proposed framework uses a two-stage optimization pipeline to generate a physically feasible $cg^+_{\text{goal}}$. (a)~Task setup: the scene comprises a set of objects together with their associated affordances. The high-level objective is to relocate the five movable items inside the cabinet. (b)~Stage 1 (\cref{sec:goal:structure}): The discrete scene-graph topology is evolved using a genetic algorithm. Candidate structures are generated via crossover and mutation to propose parent-child relations. (c)~Stage 2 (\cref{sec:goal:find_pose}): for a fixed topology, continuous edge parameters are optimized hierarchically from the root to the leaves (depth $1$ to depth $d$). The plots and snapshots (1--6, 7--8) show layer-wise convergence of object poses as the solver reduces collision cost and improves stability. (d)~If all physical constraints are satisfied (\eg, \texttt{is\_stable} $\land$ \texttt{is\_safe} in \cref{alg:pose_opt}), the final augmented contact graph $cg^+_{\text{goal}}$ is returned and passed to the subsequent planner; otherwise (N), the candidate topology is rejected, and Stage~1 resumes.}
    \label{fig:graph_structure}
    \vspace{-16pt}
\end{figure*}

\textbf{Design Principle:} 
The collision and stability costs are designed to complement each other during optimization. When penetration depth is large ($d > C_{\text{H}}$) and the overlap ratio is small ($r < 0.5$), the configuration indicates deep interpenetration and unstable support; in this case, both costs contribute strongly. For moderate penetrations ($C_{\text{L}} < d < C_{\text{H}}$), the collision term is down-weighted to balance against stability, preventing either term from dominating. When the overlap ratio is sufficient ($r > 0.5$), the object is considered stably supported; if the penetration depth remains small but positive ($0 < d < C_{\text{L}}$), the stability penalty is greatly reduced. The cost focuses on resolving residual collisions. Finally, in the absence of penetration ($d \leq 0$), only the stability term remains active, ensuring that surfaces maintain adequate overlap even in collision-free configurations. Several hyperparameters govern the cost functions: $\alpha_1=3$ and $\alpha_2=100$ control the decay rate of the stability term in different regimes, while $C_{\text{L}}=0.01$ and $C_{\text{H}}=0.10$ specify the lower and upper penetration thresholds for the collision cost. These values are fixed across all experiments and applied consistently to both the baselines and the proposed method. 

\textbf{Optimization Pipeline:}
The optimization pipeline, outlined in \cref{alg:pose_opt}, proceeds hierarchically from the root node to the leaf nodes (line 2). For each parent node $v_p$ (lines 3-4), we identify its children $\mathcal{V}_{p,c}$ (line 5) and define the decision variables $\mathbf{X}$ as the set of poses (line 7). Rather than summing per-edge costs, which can allow a large violation on a single edge, we adopt a min–max objective (lines 8–10) that explicitly penalizes the worst cases. Due to the non-convex and discontinuous nature of this landscape (arising from collision terms), we employ \ac{cmaes}~\cite{hansen2001completely}, a derivative-free evolutionary strategy, to robustly minimize the total cost and refine the object poses. 

Inside the optimization loop, we compute the aggregate metrics $d_{\max}$ (the worst-case penetration involving any child in the cluster) and $r_{\min}$ (the weakest stability overlap among the children). The objective function minimizes the combined cost of these worst-case values. As a result, the optimizer drives the system to a state where all children are safely separated from obstacles and all support relations satisfy the minimum stability margins. 
In the final step of \cref{alg:pose_opt} (lines 17-23), we evaluate the Boolean satisfiability of the structure. We verify that every active edge satisfies its specific affordance predicate (\ie, either $\mathtt{stable}(\cdot)$ for support relations or $\mathtt{contain}(\cdot)$ for containment) and that the global configuration is entirely collision-free ($\mathrm{sd} > 0$) across all relevant mesh pairs $\mathcal{M}$.
The optimization outcome is then stored in the memoization mechanism. Successful optimizations cache the optimized parameters, whereas infeasible structures are marked as invalid. Both records are subsequently reused whenever equivalent structures or substructures are encountered, avoiding redundant graph exploration and repeated parameter optimization.
\cref{fig:graph_structure}(c) illustrates this second stage.

\newcommand{\op}[1]{\operatorname{#1}}
\newcommand{\mr}[1]{\mathrm{#1}}
\newcommand{\actionset}{\Gamma}
\newcommand{\constrain}{C}

\section{TAMP on Scene Graphs}\label{sec:planning}
This section details our \ac{tamp} framework. The planner exploits the hierarchical graph structure and edge parameters to generate executable robot action sequences.
The planning process is decomposed into three stages: i)~deriving an initial set of symbolic action primitives via minimal graph edit distance, ii)~imposing necessary temporal constraints to form a partial ordering, and iii)~resolving the partial order into a geometrically feasible action-trajectory sequence. 

\subsection{Action Generation via Graph Edit Distance}\label{sec:planning:ged}
\begin{figure}[t!]
    \centering
    \includegraphics[width=0.9\linewidth]{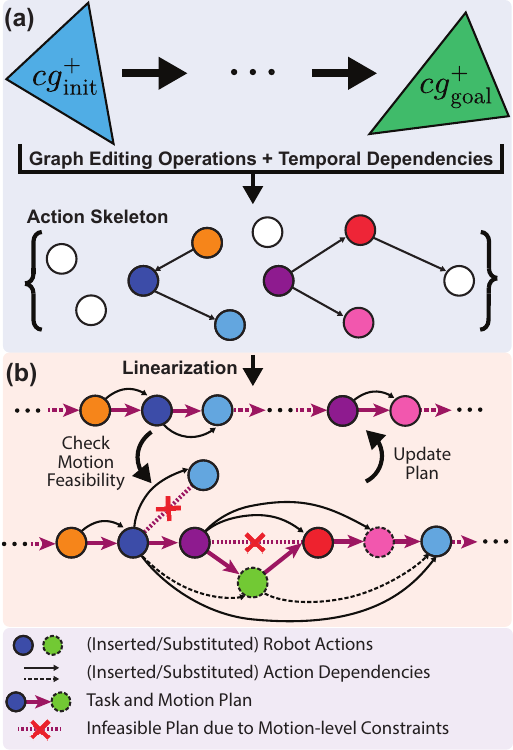}
    \caption{\textbf{An illustration of the proposed TAMP on $cg^+$.} The framework converts graph edits into a physically executable robot plan. (a)~The planner computes the \ac{ged} between the initial graph $cg^+{\text{init}}$ and the synthesized goal graph $cg^+{\text{goal}}$ to obtain a set of symbolic edit operations. Temporal dependencies are then introduced among these operations, resulting in a \ac{dag} that represents the action skeleton.
    (b)~The resulting action skeleton is linearized through topological sorting to generate a candidate action sequence.
    The candidate sequence is validated through hierarchical feasibility checks. When a transition is kinematically infeasible, the planner inserts auxiliary actions and updates dependencies to resolve infeasibilities, yielding a valid task-and-motion plan.}
    \label{fig:planning_overview}
    \vspace{-16pt}
\end{figure}

We use the \acf{ged} metric, following the graph-edit-based action generation procedure of Jiao et al.~\cite{jiao2022sequential}, to derive an initial symbolic action sequence from the current scene graph to the goal graph. The \ac{ged} computes the minimum-cost sequence of graph edit operations, including node and edge insertion, deletion, and substitution. Accordingly, the \ac{ged} between the initial augmented contact graph $cg^+_{\text{init}}$ and the goal graph $cg^+_{\text{goal}}$ is defined as:
\begin{align}
\mr{GED}(cg^+_\text{init}, cg^+_\text{goal}) =
\min_{\Gamma \in \mathbb{E}(cg^+_\text{init}, cg^+_\text{goal})}
\sum_{k=1}^{|\Gamma|} \text{cost}(e_k),
\label{eq:ged}
\end{align}
where $\Gamma = \langle e_1, \dots, e_K \rangle$ represents an edit path, $\mathbb{E}(\cdot, \cdot)$ denotes the set of all valid edit paths, and $\text{cost}(e_k)$ is a strictly positive weight assigned to operation $e_k$.
Node substitution is permitted only between nodes representing the same object. The substitution cost is only incurred when their states differ. Edge correspondence requires identical parent-child identities and affordance assignments, together with consistency of the relative transformation within a predefined threshold. All node- and edge-insertion and deletion operations incur a unit cost.
We define a natural correspondence between graph edit operations and robotic action primitives:
\begin{itemize}[leftmargin=*]
\item $\op{delete}(s^+_{i,j}) \;\mapsto\; \op{Pick}(v_i, v_j)$: Detach child $v_j$ from $v_i$.
\item $\op{insert}(s^+_{i,j}) \;\mapsto\; \op{Place}(v_i, v_j)$: Attach child $v_j$ to parent $v_i$.
\item $\op{substitute}(a^c_i, \texttt{opened}) \;\mapsto\; \op{Open}(v_i)$: Open container $v_i$.
\item $\op{substitute}(a^c_i, \texttt{closed}) \;\mapsto\; \op{Close}(v_i)$: Close container $v_i$.
\end{itemize}
In this paper, the planner is instantiated with this primitive action set; however, the proposed framework is not restricted to it. 
Applying this mapping to the optimal edit path $\actionset^*$ produces an initial unordered action set $\actionset$, as illustrated in \cref{fig:planning_overview}(a).

\subsection{Temporal Dependencies and Constraints}\label{sec:planning:constraints}
The action set $\actionset$ specifies \emph{what} manipulations are required, but it does not encode \emph{when} they should be executed. To impose temporal structure, we introduce a constraint set $\constrain$ that induces a partial order $\prec$ over $\actionset$; \ie, $e_i \prec e_j$ indicates that action $e_i$ must be completed before $e_j$. We categorize these temporal dependencies into three types:

\textbf{Action Precedence:}
These constraints arise naturally from the semantics of pick-and-place operations:  
\begin{itemize}[leftmargin=*]
\item A \textit{place} action must occur after the corresponding \textit{pick}:  
\[
\op{Pick}(v_i,v_j) \prec \op{Place}(v_{i'},v_j), \quad \forall v_j \in V \setminus \{v_r\}.
\]
\item To preserve motion continuity, a \textit{pick} must be immediately followed by its paired \textit{place}:  
\[
\mr{succ}(\op{Pick}(v_i,v_j)) = \op{Place}(v_{i'},v_j).
\]
\end{itemize}

\textbf{Structural Eligibility:}
Modifying the attribute pair of a parent node (\ie, reorienting it to expose a different support surface) is physically impossible if it currently supports other objects. Let $st(v_p)$ be the set of descendants supported by $v_p$ in the current graph. The parent $v_p$ becomes eligible for manipulation only after its subtree is cleared:
\begin{equation}
\forall v_c \in st(v_p), \quad \op{Pick}(v_p, v_c) \prec \op{Reorient}(v_p).
\end{equation}

\textbf{Container Accessibility:}
For containers, the internal volume is accessible only when the container is in the $\mathtt{opened}$ state. Let $st_{\mathtt{contain}}(v_e)$ denote the set of descendants linked to container $v_e$ via a $\mathtt{contain}$ relation. Any manipulation of these descendants must be bracketed by open/close operations:
\begin{equation}
\op{Open}(v_e) \prec \{ \op{Act}(\cdot, v_j) \mid v_j \in st_{\mathtt{contain}}(v_e) \} \prec \op{Close}(v_e),
\end{equation}
where $\op{Act}$ represents any $\op{Pick}$ or $\op{Place}$ involving $v_j$.

The tuple $(\actionset, \constrain)$ defines a Directed Acyclic Graph (DAG) representing the plan skeleton. A valid plan must be a linear extension of this DAG that satisfies geometric constraints.

\subsection{Topological Sort with Hierarchical Feasibility}\label{sec:planning:sort}
The TAMP problem is solved by finding a sequence of action-trajectory pairs $\mathbf{\Pi} = \langle (e_1, Q_1), \ldots, (e_N, Q_N) \rangle$ that respects the logical constraints $\constrain$ and is executable in the configuration space $\mathcal{Q}_{\text{free}}$.
We integrate topological sorting with geometric reasoning via a forward search. The search state is defined as $S_k = (\actionset_{\text{rem}}, cg^+_k)$, where $\actionset_{\text{rem}} \subseteq \actionset$ is the set of pending actions and $cg^+_k$ is the current scene graph. At each step, the planner selects a candidate action $e_i \in \actionset_{\text{rem}}$ whose predecessors have been satisfied and verifies its feasibility through a hierarchical feasibility check:
\begin{enumerate}[leftmargin=*]
\item The post-action graph $cg^+_{k+1}$ must satisfy stability constraints (\cref{eq:phys-feas}) and be collision-free (\cref{eq:collision}).
\item The swept volume of the manipulated object during the transition must not collide with the static environment. For articulated objects, kinematic limits are verified.
\item A collision-free trajectory $Q_i \in \mathcal{Q}_{\text{free}}$ must exist. This is determined by a motion planning query connecting the robot's current configuration to the grasp/place pose defined by the edge parameters $\mathbf{p}^t_{i,j}$.
\end{enumerate}

This hierarchical verification allows the planner to prune logically valid but geometrically infeasible branches early in the search process.

\subsection{Resolving Geometric Conflicts}\label{sec:planning:conflicts}

Even with temporal dependencies enforced, geometric conflicts often arise during planning due to collisions, blocked motions, or unreachable grasps. To improve recoverability from motion-level infeasibility, we augment the current action skeleton by dynamically inserting auxiliary actions and trajectories when conflicts are detected. This expands $\actionset$ and $\constrain$ during planning, ensuring that every step remains executable.

\textbf{Post-action infeasibility:}
If placing the target object $v_j$ at its goal node $v_{\mathrm{goal}}$ violates stability, collision, or reachability constraints, the object may first be transferred through a feasible temporary swap node $v_{\mathrm{swap}}$:
\begin{align}
\op{Pick}(v_{\mathrm{cur}},v_j)
&\prec
\op{Place}(v_{\mathrm{swap}},v_j)
\prec
\op{Pick}(v_{\mathrm{swap}},v_j) \nonumber\\
&\prec
\op{Place}(v_{\mathrm{goal}},v_j).
\end{align}
The node $v_{\mathrm{swap}}$ need not be a dedicated swap-only location. It is selected from currently available placement nodes that permit stable, collision-free, and reachable temporary placement and subsequent retrieval.

\textbf{Transition infeasibility:}
If a transition is infeasible because of collision with movable objects, the planner identifies the obstructing objects from their collision frequencies across the IK or motion candidates and temporarily relocates the highest-ranked obstruction using the same buffer-based procedure.

\textbf{Kinematic reachability:}
If no collision-free IK solution exists, the planner repeats the IK query while excluding movable objects from the collision environment. Failure in this relaxed environment is treated as intrinsic kinematic infeasibility. Otherwise, the movable objects that collide most frequently with the relaxed IK candidates are treated as obstructions and considered for auxiliary relocation.

\textbf{Relocation pruning:}
Relocation of the same object to the same swap node under an unchanged parent-child affordance assignment is pruned when the corresponding relocation state has already been explored, unless the action produces a goal placement or changes the object's support assignment. This rule suppresses redundant relocation cycles while preserving necessary reorientation and support-changing actions.

\begin{algorithm}[t]
\scriptsize
\LinesNumbered
\caption{TAMP on $cg^+$}
\label{alg:closed_loop_tamp}
\KwIn{Initial graph $cg^+_\text{init}$, Task objectives $R_t$}
\KwOut{Feasible TAMP plan $\mathbf{\Pi}$}
Initialize generation $g \leftarrow 0$, population $\mathcal{P} \leftarrow \varnothing$, checked graph $\mathcal{H} \leftarrow \varnothing$\;
\While{$g < G_{\max}$}{
$\mathcal{P}, g \leftarrow$ \textsc{GeneticAlgorithm}($\mathcal{P}, g, cg^+_\text{init}, R_t$)\;
\ForEach{candidate graph $\hat{cg}^+ \in \mathcal{P}$}{
\If{$\exists \bar{cg}^+ \in \mathcal{H}$ such that \textsc{Equivalent}($\bar{cg}^+, \hat{cg}^+$)}{
\textbf{continue}\;
}
$cg^+_{\text{goal}}, \texttt{valid} \leftarrow$ \textsc{OptimizeScene}($\hat{cg}^+$)\;
\If{\texttt{valid}}{
$\actionset \leftarrow \textsc{GED}(cg^+_\text{init}, cg^+_{\text{goal}})$\;
$\constrain \leftarrow \textsc{GenConstraints}(\actionset, cg^+_\text{init})$\;
$\mathbf{\Pi} \leftarrow$ \textsc{PlanMotion}($\actionset, \constrain, cg^+_\text{init}$)\;
\If{$\mathbf{\Pi} \neq \varnothing$}{
\Return $\mathbf{\Pi}$\;
}
}
$\mathcal{H} \leftarrow \mathcal{H} \cup \{\hat{cg}^+\}$\;
}
Remove skipped or duplicate candidates from $\mathcal{P}$\;
}
\Return $\varnothing$ (failure)\;
\end{algorithm}

\begin{figure}[t!]
    \centering
    \begin{subfigure}[t]{\linewidth}
        \centering
        \includegraphics[width=\textwidth]{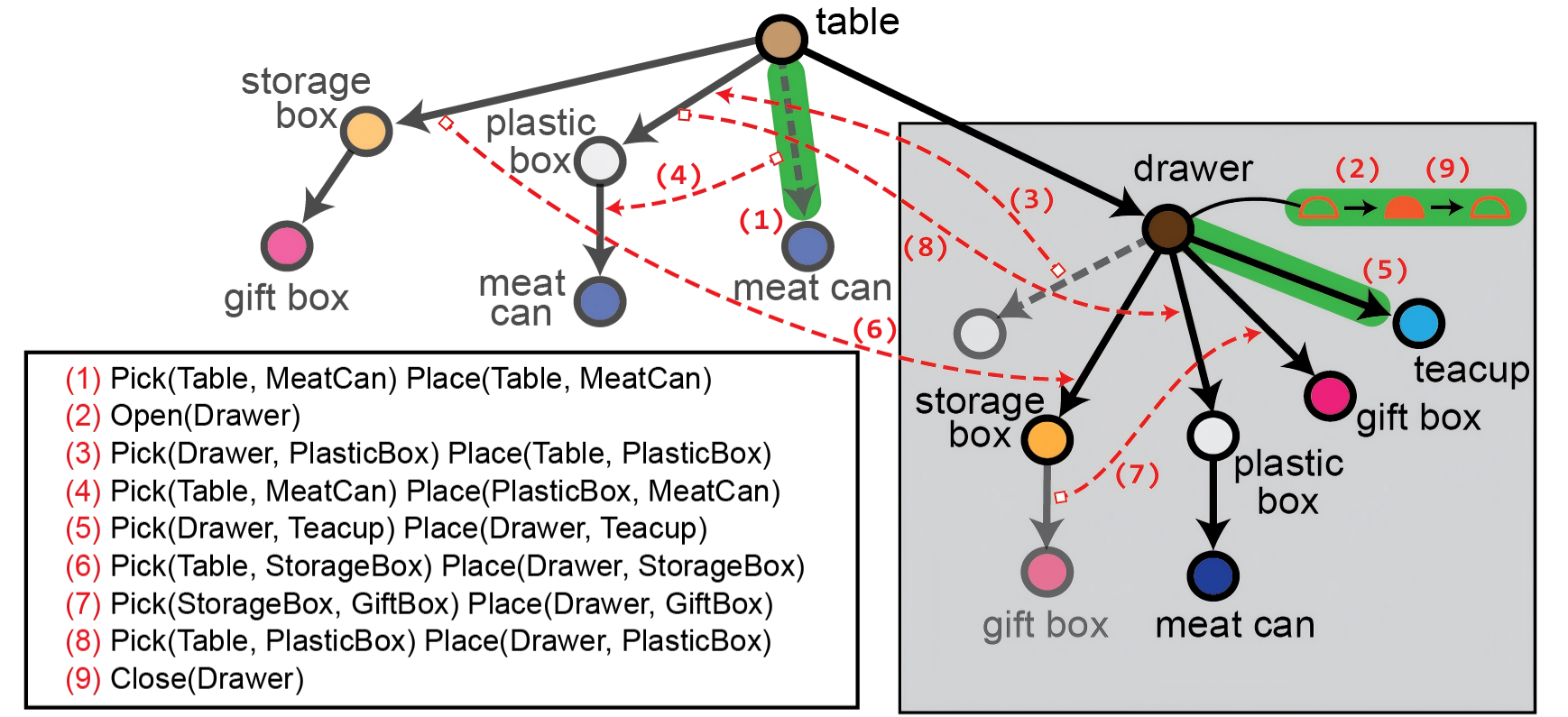}
        \caption{}
    \end{subfigure}%
    \\
    \begin{subfigure}[t]{\linewidth}
        \centering
        \includegraphics[width=\textwidth]{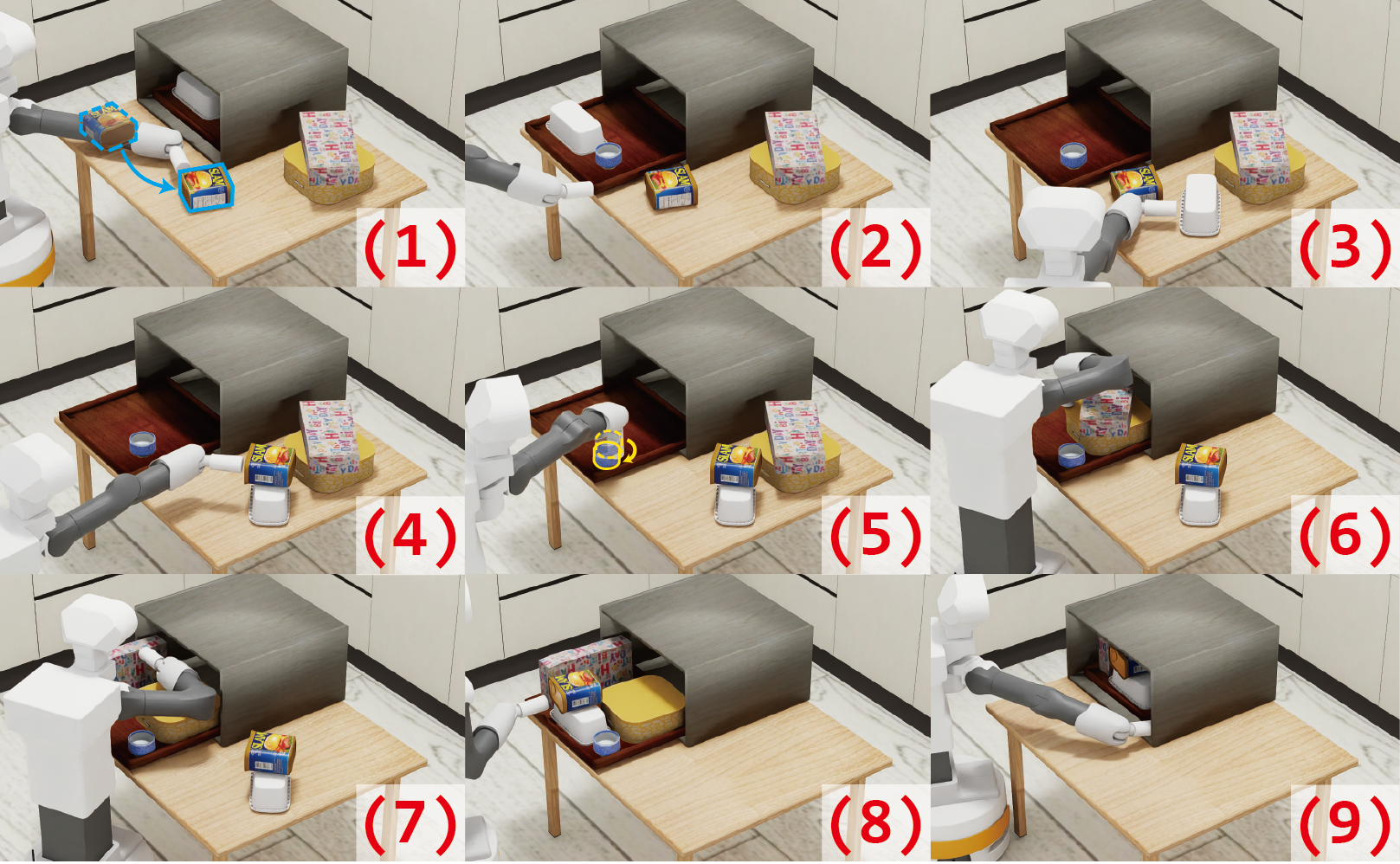}
        \caption{}
    \end{subfigure}%
    \caption{\textbf{An example sequence for an object rearrangement task}. (a) The schematic illustrates the graph edit operations. The sequence highlights the planner's ability to resolve temporal dependencies and geometric conflicts: the robot must move the can away (Action 1) so that the robot can open the drawer (Action 2) to access the workspace, temporarily move the plastic box to the table (Action 3, utilizing the table as a swap node), and put the can on the plastic box (Action 4) before placing them back into the drawer (Action 8). (b) Sequential snapshots of the mobile manipulator executing the synthesized plan.}
    \label{fig:planning}
    \vspace{-16pt}
\end{figure}

\subsection{Closed-loop TAMP Pipeline}
\cref{alg:closed_loop_tamp} summarizes the proposed pipeline. The algorithm takes as input the initial augmented contact graph $cg^+_{\text{init}}$ and the task objectives $R_t$ (line~1). It maintains a population $\mathcal{P}$ of candidate goal graphs that evolves over generations $g \in [0, G_{\max}]$ using a genetic algorithm (lines~2--3). Each candidate $\hat{cg}^+$ is first compared against the set $\mathcal{H}$ of previously evaluated graphs to avoid redundant computation (lines~5--7). Candidates that pass these checks are refined by \textsc{OptimizeScene}, which optimizes continuous edge parameters to improve stability and avoid collisions (line~8). 
For any candidate that satisfies the task objectives, \textsc{PlanMotion} expands the corresponding edit sequence into a full TAMP solution $\mathbf{\Pi}=\langle(e_0,Q_0),\dots,(e_T,Q_T)\rangle$ (lines~10--12), as illustrated in \cref{fig:planning_overview}(b). If a valid plan is found, the algorithm terminates successfully (lines~13--14). Otherwise, the candidate is added to $\mathcal{H}$, and the search continues (line~17). At the end of each generation, skipped or duplicate candidates are removed from $\mathcal{P}$ (line~19). 
Candidate graphs are considered duplicates when every object has the same parent node and the same parent-child affordance assignments. Only one representative of each equivalent support topology is retained for continuous parameter optimization.
If no feasible plan is found after $G_{\max}$ generations, the algorithm terminates with failure (line~21). An example planning result for the tabletop object rearrangement task introduced in \cref{fig:graph_structure} is shown in \cref{fig:planning}.

\begin{figure*}[t!]
    \centering
    \includegraphics[width=0.9\linewidth]{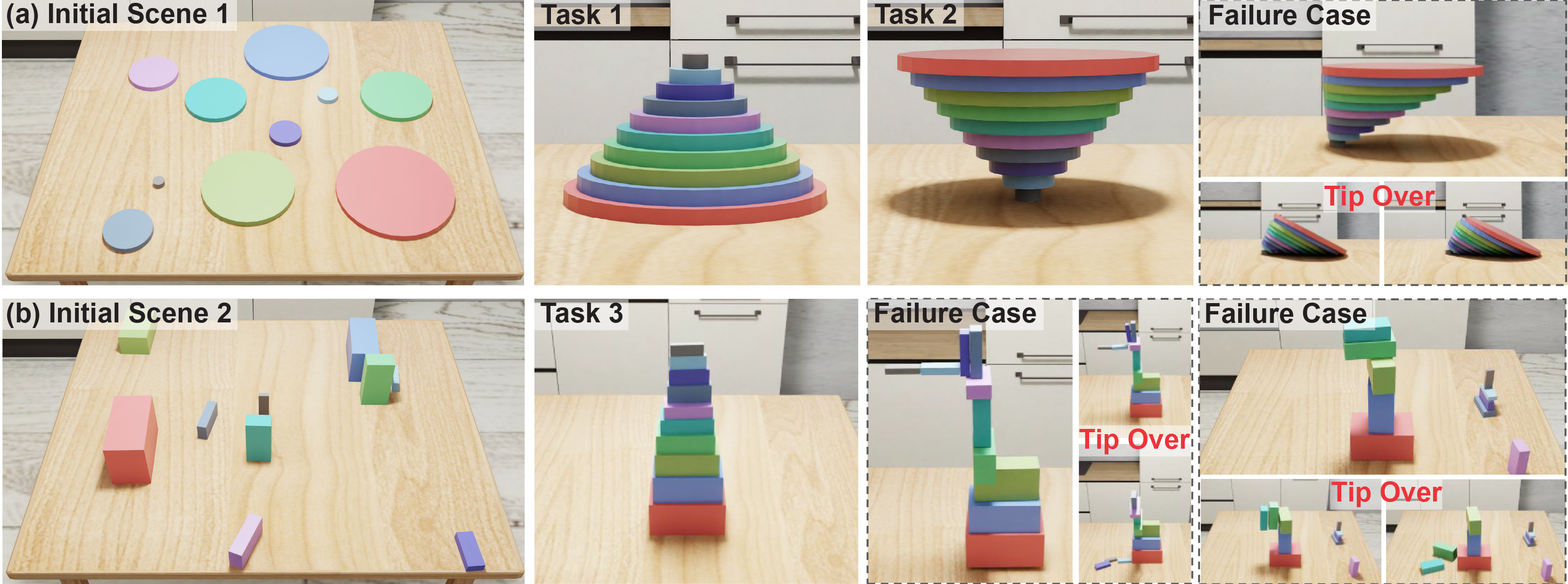}
    \caption{\textbf{Experiment~1 setup and representative failure cases.} We consider two initial scenes: (a) plates and (b) boxes. Tasks~1 and~2 study plate stacking under two stacking configurations, while Task~3 focuses on box stacking with rotationally asymmetric face orientations. Representative failure cases for the baseline are shown.}
    \label{fig:exp1_setup}
    \vspace{-16pt}
\end{figure*}

\section{Experiments}\label{sec:experiments}
Our experiments evaluate the proposed G-TAMP framework and are designed to validate three core claims:
\begin{enumerate}[leftmargin=*]
    \item \textbf{Scalability in long-horizon tasks:} We show that the proposed graph-based representation mitigates the combinatorial growth commonly encountered in sampling-based \ac{tamp}, yielding more favorable scaling as task complexity increases (\cref{sec:experiments:exp1}).
    \item \textbf{Resolution of geometric constraints:} We demonstrate that our method resolves tightly coupled constraints, including structural stability, containment hierarchies, and kinematic obstructions, which are often challenging for flat task planners (\cref{sec:experiments:exp2}).
    \item \textbf{Integrated real-world deployment:} We demonstrate that integrating VLM-based perception with the proposed \ac{cga} enables end-to-end task execution in physical environments from natural-language instructions (\cref{sec:experiments:exp3}).
\end{enumerate}

\subsection{Experiment~1: Comparison with Baselines}\label{sec:experiments:exp1}
This experiment quantitatively compares the proposed G-TAMP framework with state-of-the-art sampling-based \ac{tamp} baselines and assesses whether graph-based scene representations improve scalability as task horizon and combinatorial complexity increase.

\textbf{Task setup:}
We design three object-rearrangement tasks (see \cref{fig:exp1_setup}) that isolate representative combinatorial and geometric challenges:
\begin{enumerate}[leftmargin=*]
\item \textit{Task 1: Ordered plate stacking.} The robot must stack a set of plates (\cref{fig:exp1_setup}(a) Initial Scene 1) such that each smaller plate is placed on top of a larger one. Although the instruction does not specify an explicit order, the geometric constraints induce a unique goal state (largest-to-smallest; \cref{fig:exp1_setup}(a) Task 1). This task evaluates the planner's ability to infer a feasible sequential order from geometric relations.
\item \textit{Task 2: Inverted plate stacking.} As the conceptual inverse of Task~1, the robot must place larger plates on top of smaller ones (\cref{fig:exp1_setup}(a) Task 2), which yields a smallest-to-largest goal. This task stresses reasoning about \emph{structural stability}: the feasible placement region for an object depends on the aggregate \ac{com} of the entire supported subtree. Solving it requires tight coupling between discrete action selection and nested stability constraints.
\item \textit{Task 3: Box stacking.} The robot stacks boxes from smallest to largest. Unlike rotationally symmetric plates, boxes require jointly selecting discrete affordances (\ie, which face to place) and continuous pose parameters. This added decision dimension substantially enlarges the search space, further challenging solver efficiency and scalability.
\end{enumerate}

\textbf{Baselines:}
We compare G-TAMP against \textit{PDDLStream}~\cite{garrett2020pddlstream}, an open-source and widely used TAMP framework that interleaves PDDL-based symbolic search with stream-based continuous parameter sampling. The PDDL domain encodes the general symbolic structure of the rearrangement problem, but does not include manually specified object orderings or solution skeletons. We implement two domain-specific streams: i) a generator that samples stable relative placements for a child object with respect to a supporting or containing parent, and ii) a test stream that verifies collision-free configurations between objects.
To isolate the contribution of the proposed graph representation from the symbolic search algorithm, we additionally evaluate \textit{PDDLStream w/ Graph}. This variant retains the standard PDDL symbolic search but provides its streams with the evolving $cg^+$ representation. The graph information is used to reject incompatible parent-child affordance assignments, preserve existing object substructures during placement sampling, and perform collision and stability checks using the geometry of the corresponding composite subgraphs.
For a fair comparison, both PDDLStream variants and G-TAMP use the same object geometry, support and containment affordance definitions, stability criteria, collision-checking modules, and thresholds. They also employ the same \ac{cmaes}-based placement optimizer. Thus, \textit{PDDLStream w/ Graph} receives the same graph-level structural and feasibility information as G-TAMP; the principal difference lies in how this information is organized and exploited during planning.
In this experiment, we focus exclusively on object-level geometric planning. Neither the baselines nor G-TAMP consider robot-level kinematic constraints, such as grasp reachability, \ac{ik} feasibility, or collision-free robot motion.

\begin{figure*}[t!]
    \centering
    \includegraphics[width=0.9\linewidth]{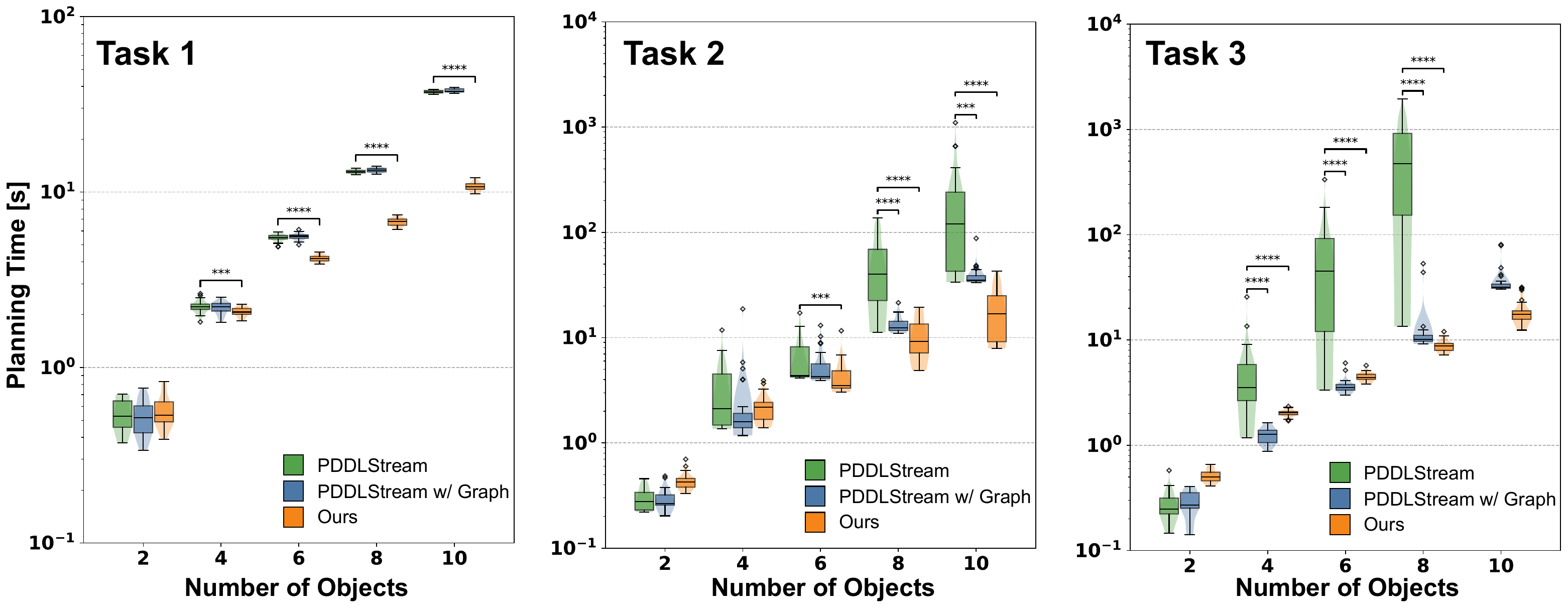}
    \caption{\textbf{Experiment~1 results:} planning time versus number of objects across three tasks.}
    \label{fig:exp1_data}
    \vspace{-16pt}
\end{figure*}

\textbf{Metrics:}
To ensure statistical robustness, we execute the experiments until 30 successful trials (\ie, both logically correct and physically feasible) are obtained for each method across varying problem complexities, parameterized by the object count $N \in \{2, 4, 6, 8, 10\}$. The primary performance metric is \textit{Planning Time}, defined as the total computation time required to find one valid solution. To enforce termination, each planning query is subject to a global timeout of 1000 seconds or a maximum limit of 500 restart attempts.

\textbf{Results and analysis:} \cref{fig:exp1_data} reports planning time (log scale) as a function of the number of objects. Statistical significance is denoted by asterisks (****: $p < 10^{-4}$, ***: $p < 10^{-3}$). Across all tasks, the proposed G-TAMP framework consistently outperforms both the standard PDDLStream baseline and the PDDLStream w/ Graph ablation, achieving shorter planning times and more favorable scaling with increasing complexity.

In Task~1, all methods achieve comparable performance for small problem instances ($N=2$). As $N$ grows, however, standard PDDLStream exhibits a steep increase in planning time. The underlying cause is combinatorial: the symbolic planner faces a combinatorial search space of up to \(N!\) possible orderings before recovering the unique feasible sequence. The \textit{PDDLStream w/ Graph} variant behaves similarly to the vanilla baseline. In this task, pose choices have a negligible impact on structural stability because each smaller plate is placed within the support affordance of a larger plate. The graph representation can encode valid support relations, but it does not by itself resolve the \emph{sequencing} burden imposed on the PDDL solver.
In contrast, G-TAMP scales more favorably under the proposed bilevel strategy, with planning times remaining on the order of $10^{1}$~s even at $N=10$. This gain follows from the hierarchical decomposition: graph synthesis rapidly recovers a feasible goal configuration, after which the planning procedure incrementally expands the \ac{ged}-derived action skeleton with minimal backtracking.

Task~2 highlights the effect of coupled structural-stability constraints. The vanilla PDDLStream baseline exhibits high variance and rapidly increasing planning time. The primary difficulty is that stability is inherently recursive: a locally feasible placement can become invalid once the aggregate \ac{com} of the entire supported subtree is considered. This global coupling is poorly captured by local sampling. In particular, PDDLStream stream samplers typically propose poses for individual parent-child pairs, and therefore struggle to satisfy subtree-level stability constraints without extensive resampling and backtracking.
The \textit{PDDLStream w/ Graph} variant improves over the vanilla baseline, indicating that the scene-graph representation can prune the sampling space by restricting candidate poses to those consistent with global structure. Nevertheless, G-TAMP still outperforms this ablation by roughly an order of magnitude. G-TAMP evaluates both local and subtree-level stability directly on the graph-based scene representation, allowing it to prune infeasible goal structures early. In contrast, the PDDL-based ablation must still alternate between symbolic branching and pose sampling to find a physically feasible task-motion plan.

Task~3 is the most challenging setting, as it couples discrete affordance decisions (\ie, selecting box faces) with continuous pose parameters. Vanilla PDDLStream exhibits a pronounced combinatorial blow-up: planning time increases sharply by $N=6$, and the solver fails to return solutions reliably for larger instances (reflected by missing data points at $N=10$). 
Although the ablation improves both efficiency and reliability (as evidenced by reduced variance), its scaling remains steeper than that of G-TAMP. 

Across all tasks, G-TAMP exhibits more favorable scaling behavior than the baselines as task complexity increases. The results also indicate that the graph-based representation alone provides an effective structural heuristic that can improve a conventional \ac{tamp} solver, while the full G-TAMP pipeline exploits this representation more completely to achieve efficient and scalable planning in long-horizon problems.

\begin{figure*}[t]
    \centering
    \includegraphics[width=0.9\linewidth]{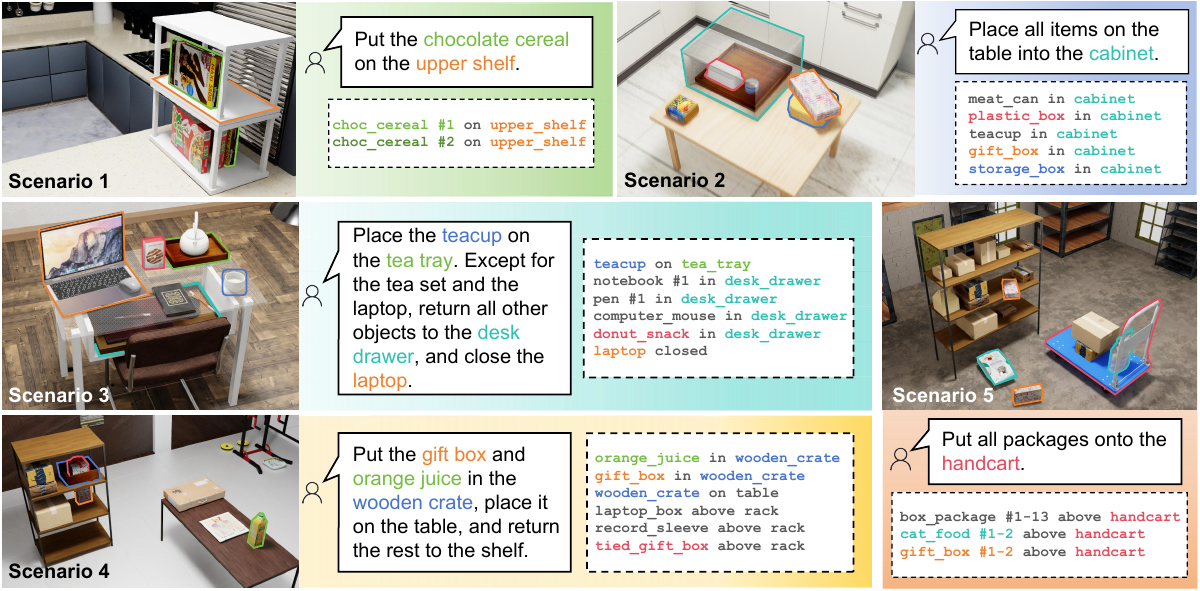}
    \caption{\textbf{Experiment 2 setup for five household scenarios.} For each scenario, we show the initial scene configuration, the high-level natural language instruction (solid textbox), and the corresponding semantic relational constraints (dashed textbox) that define the task objective.}
    \label{fig:benchmark_setup}
    \vspace{-12pt}
\end{figure*}

\begin{figure*}[t!]
    \centering
    \includegraphics[width=0.9\linewidth]{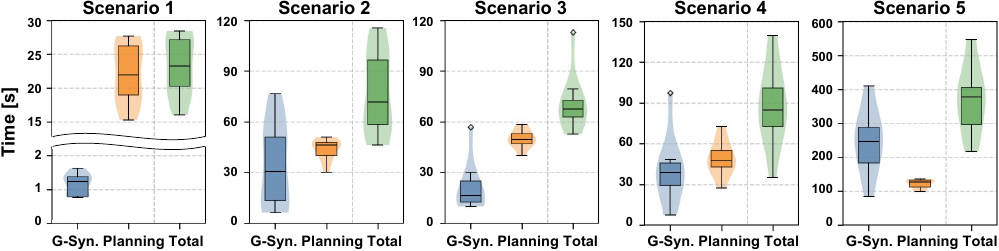}
    \caption{\textbf{Experiment~2 (Evaluation~1) results:} runtime decomposition across five household scenarios.}
    \label{fig:evaluation1}
    \vspace{-16pt}
\end{figure*}

\subsection{Experiment~2: Tests across Household Scenarios}\label{sec:experiments:exp2}
\newcommand{\GTAMPwoIK}{G-TAMP w/o MC}
This experiment evaluates the capability of G-TAMP to resolve tightly coupled geometric and logical constraints, such as containment, kinematic obstruction, and confined spaces---which are typical failure modes for purely symbolic planners.

\textbf{Task setup:}
We construct a benchmark suite of five household scenarios, shown in \cref{fig:benchmark_setup}. Each scenario isolates a specific planning challenge: kinematic accessibility under occlusions (Scenario~1), reasoning over containers and articulated mechanisms together with their induced logical dependencies (Scenarios~2--3), and large-scale rearrangement in highly confined, cluttered environments that require the planner to reason about stacking and spatial organization (Scenarios~4--5).
All experiments are performed in simulation with a TIAGo mobile manipulator, equipped with a 7-DoF arm, a 1-DoF prismatic torso, and a 3-DoF mobile base.
To increase planning robustness in cluttered workspaces, each object is annotated with a dense set of more than 200 pre-sampled grasp poses distributed over all valid affordance surfaces. While this increases the combinatorial search space, such coverage increases the likelihood of finding feasible kinematic solutions in confined settings.
Motion planning is performed with cuRobo~\cite{curobo}, using the \ac{akr} framework~\cite{jiao2025integration}. This integration enables efficient, unified \ac{smmp} that accounts for both rigid and articulated objects.
The GA uses a population size of 50, a mutation probability of 0.5, 10 crossover offspring per generation, and a maximum of 30 generations. CMA-ES uses a population size of 100, an initial step size of 0.05, a maximum of 1000 iterations, a function tolerance of $10^{-4}$, and a 10~s timeout. For Scenario~5 of Experiment~2, the GA generation limit and CMA-ES timeout are increased to 100 generations and 50~s, respectively.

\textbf{Evaluations and Metrics:} 
We conduct two complementary evaluations to quantify end-to-end performance and isolate the contribution of motion-feasibility reasoning.

\textit{Evaluation~1: End-to-end system evaluation.}
This setting evaluates the complete pipeline, from parsing the task specification to producing an executable task and motion plan. For each scenario, we run 10 independent trials and report the runtime decomposed into:
\begin{itemize}[leftmargin=*]
\item \textit{G-Syn.}: time to synthesize a physically feasible goal graph;
\item \textit{Planning}: time to derive the action sequence and motion trajectories conditioned on the synthesized goal;
\item \textit{Total}: overall runtime.
\end{itemize}

\begin{figure*}[t!]
    \centering
    \includegraphics[width=0.9\linewidth]{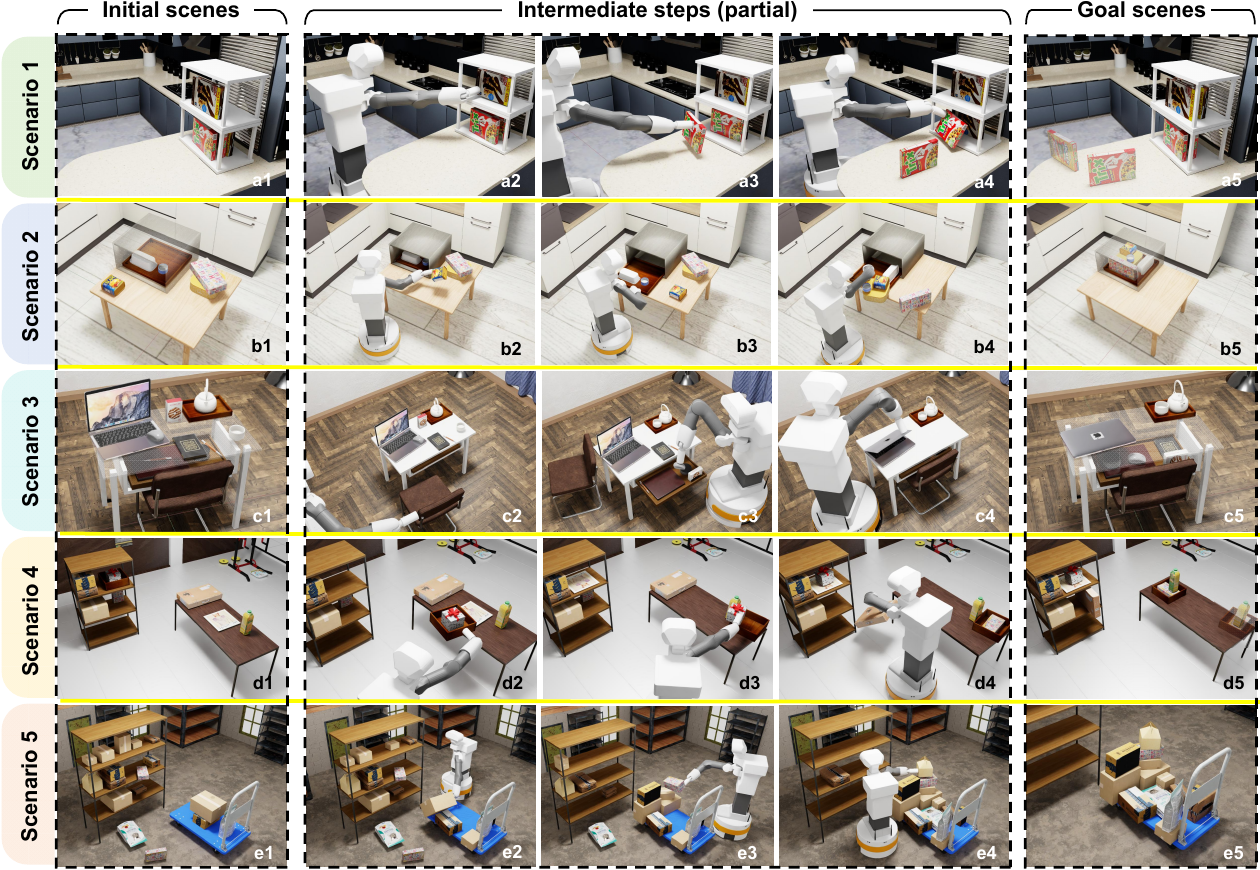}
    \caption{\textbf{Planning snapshots for five household scenarios.} For each scenario, we show the initial scene (left), an example synthesized goal scene (right), and intermediate snapshots (middle) illustrating execution from the initial state to the goal.}
    \label{fig:benchmark_steps}
    \vspace{-12pt}
\end{figure*}

\begin{table*}[!b]
\vspace{-14pt}
\centering
\caption{\textbf{Experiment~2 (Evaluation~2) results:} comparison with the motion-feasibility ablation across five scenarios.}
\label{tab:evaluation2}
\resizebox{\textwidth}{!}{%
\setlength{\tabcolsep}{4pt}%
\renewcommand{\arraystretch}{1.05}%
\begin{tabular}{lccccccccccccccc}
\toprule
\multirow{2}{*}{Method} &
\multicolumn{3}{c}{Scenario 1} &
\multicolumn{3}{c}{Scenario 2} &
\multicolumn{3}{c}{Scenario 3} &
\multicolumn{3}{c}{Scenario 4} &
\multicolumn{3}{c}{Scenario 5} \\
\cmidrule(lr){2-4}\cmidrule(lr){5-7}\cmidrule(lr){8-10}\cmidrule(lr){11-13}\cmidrule(lr){14-16}
& Time (s) & Length & SR
& Time (s) & Length & SR
& Time (s) & Length & SR
& Time (s) & Length & SR
& Time (s) & Length & SR \\
\midrule
\GTAMPwoIK{} &
0.2 & 4.8 & 0/10 &
3.2 & 17.8 & \textbf{10/10} &
3.4 & 25.6 & 9/10 &
2.4 & 13.0 & 3/10 &
4.9 & 34.0 & 3/10 \\
G-TAMP &
23.1 & 8.6 & \textbf{10/10} &
49.5 & 17.4 & \textbf{10/10} &
48.1 & 25.8 & \textbf{10/10} &
48.9 & 13.0 & \textbf{10/10} &
133.3 & 34.0 & \textbf{10/10} \\
\bottomrule
\end{tabular}%
}
\end{table*}

\textit{Evaluation~2: Motion-feasibility ablation.}
To isolate the contribution of motion-feasibility checks, we fix a goal graph for each scenario (visualized in the last column of \cref{fig:benchmark_steps}). Fixing the goal decouples planning performance from the stochasticity of graph synthesis. We perform 10 repeated planning runs per scenario and report success rate (SR), average planning time (Time, reported in seconds), and average plan length (Length).
We compare G-TAMP against a variant without motion-feasibility checking, denoted as \textit{\GTAMPwoIK{}}. Of note, \GTAMPwoIK{} still enforces \emph{state feasibility}, ensuring that each intermediate graph state is collision-free and stable. Still, it ignores \emph{transition feasibility} by assuming that any feasible state is reachable from its predecessor.

\begin{figure*}[t!]
    \centering
    \includegraphics[width=0.9\linewidth]{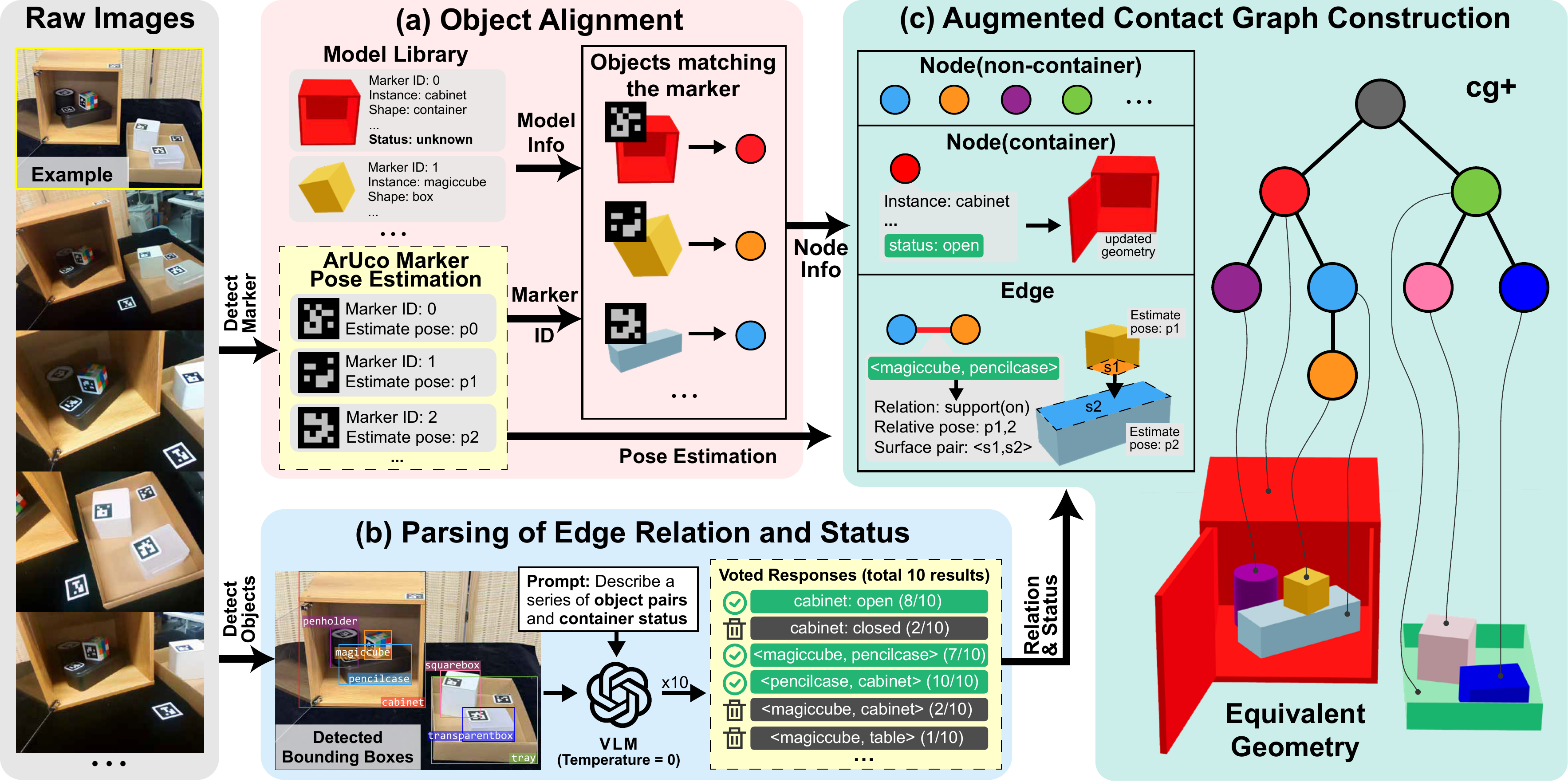}
    \caption{\textbf{VLM-based perception and graph parsing.} The framework constructs the initial augmented contact graph $cg^+_{\text{init}}$ from RGB-D observations. 
    (a)~We estimate 6D object poses by detecting ArUco markers and retrieving the associated CAD models and object properties (\eg, shape type) from a predefined \emph{Model Library}. 
    (b)~A \ac{vlm} is prompted using the bounding boxes detected by YOLO to infer inter-object relations (\eg, \texttt{magic cube} on \texttt{pencil case}) and container states (\eg, \texttt{cabinet}: \texttt{opened}).
    (c)~We fuse the geometric estimates from (a) with the semantic relations from (b) to instantiate nodes and edges for \ac{cga}, yielding a physically grounded environment representation.}
    \label{fig:setup}
    \vspace{-16pt}
\end{figure*}

\textbf{Results and analysis:}
\cref{fig:evaluation1} reports the results of Evaluation~1. Two trends stand out. First, \textit{Planning} remains comparatively stable across Scenarios~1--4, while \textit{G-Syn.} contributes to increasing variance as the scene becomes more constrained and the goal topology becomes more under-specified. In particular, Scenario~5 is distinctly harder: \textit{G-Syn.} dominates the total runtime, reflecting the increased combinatorics of synthesizing a goal that requires stacking and organizing objects on a confined handcart. Despite this, the pipeline remains tractable and produces long-horizon solutions (over 30 actions) within a practical runtime. This setting is representative of cases in which traditional sampling-based \ac{tamp} solvers struggle to scale. This suggests that the graph abstraction absorbs substantial task complexity without destabilizing downstream motion planning. Also, this separation is valuable in practice because it localizes where additional heuristics or learning-based priors would most effectively reduce runtime.

\cref{tab:evaluation2} summarizes Evaluation~2, and \cref{fig:benchmark_steps} visualizes representative plans. This evaluation isolates the contribution of motion-feasibility reasoning by fixing the goal graph and comparing G-TAMP against the motion-feasibility ablation. The ablation is consistently faster in raw planning time, but this speedup stems from assuming transition feasibility and therefore comes at the expense of reliability. Concretely, the ablation fails in Scenario~1 ($0/10$) and degrades sharply in Scenarios~4--5 ($3/10$), while G-TAMP achieves $10/10$ success across all five scenarios. Importantly, the average plan lengths are nearly identical for Scenarios~2--5, so the success-rate gap is not attributable to shorter horizons. Instead, the ablation typically fails because it cannot infer a feasible temporal ordering of actions under motion constraints, even when a comparable set of actions exists. 	This highlights the necessity of validating transition feasibility rather than only enforcing collision-free and stable states.

Evaluation~2 also reveals when state-level reasoning suffices and when it does not. In Scenarios~2--3, the ablation attains high success (10/10 and 9/10), suggesting that the dominant constraints in these scenes manifest as static state feasibility (\eg, obstructed articulations that already induce collisions at the attempted intermediate states; see \cref{fig:benchmark_steps}(b2)(c2)(c3)), which can be detected without full trajectory reasoning. In contrast, Scenarios~1, 4, and~5 are dominated by constraints from robot embodiment and motions. Scenario~1 is dominated by occlusion and swept-volume constraints, and the ablation fails to insert necessary actions to remove obstructions (\cref{fig:benchmark_steps}(a3)(a4)). Scenario~4 exposes reachability-induced ordering: the target becomes reachable only after relocating its container (\cref{fig:benchmark_steps}(d2)(d3)), a dependency invisible to purely symbolic or state-feasibility checks. Scenario~5 stresses narrow passages and cluttered transits, where state feasibility alone is insufficient to prevent robot-scene collisions.

\begin{figure*}[t!]
    \centering
    \includegraphics[width=\textwidth]{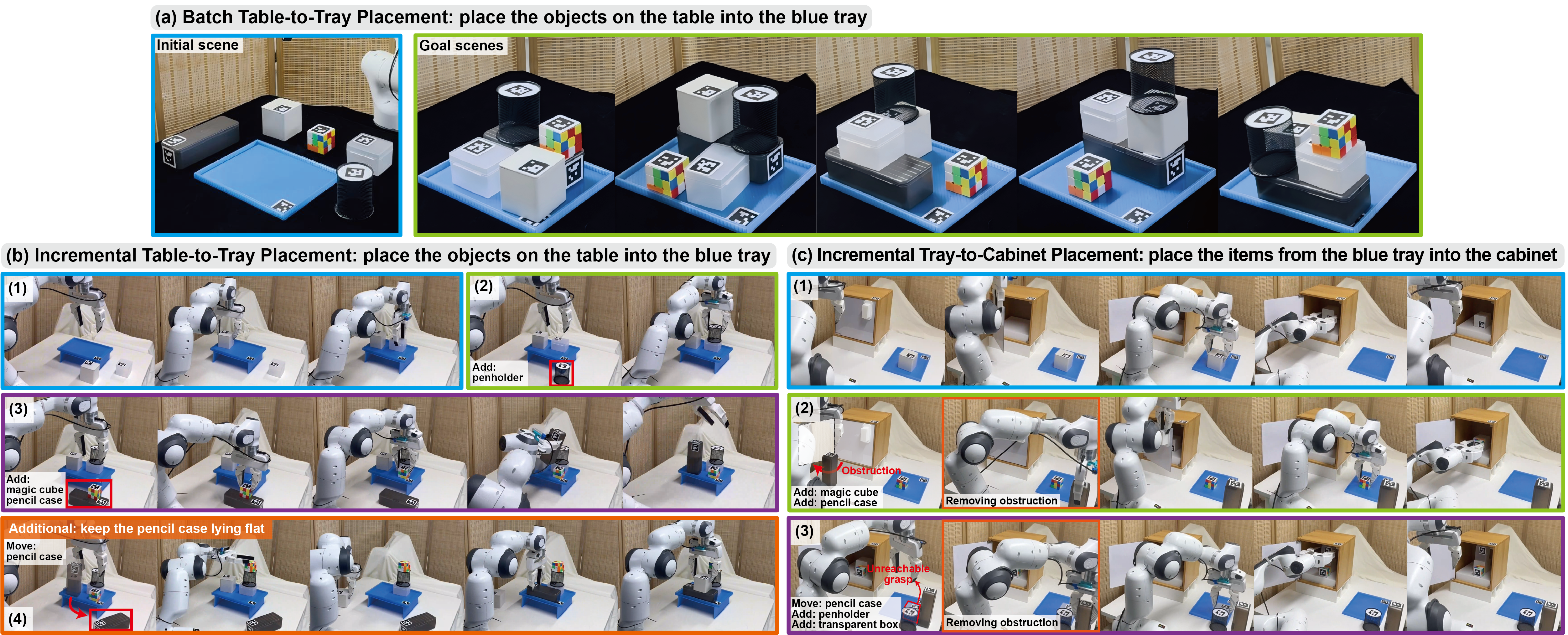}
    \caption{\textbf{Results for real-world experiments.} (a) In the batch table-to-tray placement task, the system rearranges all objects from the table into the blue tray within a single planning episode. (b) In the incremental table-to-tray placement task, the system adaptively handles newly added objects and spatial constraints through incremental graph synthesis and replanning. (c) In the incremental tray-to-cabinet placement task, the system dynamically inserts auxiliary buffering actions to resolve door-opening collisions and grasp occlusions.}
    \label{fig:real-world}
    \vspace{-16pt}
\end{figure*}

\subsection{Real-World Experiments}\label{sec:experiments:exp3}
To validate applicability and practical effectiveness in physical environments, we conduct a quantitative planning evaluation together with qualitative real-world case studies on a physical manipulator. Our objective is to show that, by constructing the \ac{cga} online from perceptual observations, the system can autonomously solve long-horizon tasks that require semantic reasoning, must adapt to scene changes, and remain feasible under kinematic constraints.

\subsubsection{Perception Module}
Our physical deployment uses a VLM-based perception module (GPT-4o) that instantiates the initial augmented contact graph by fusing geometric estimation with semantic parsing, as illustrated in \cref{fig:setup}. 
To enable efficient online operation, we maintain a precomputed \emph{Model Library}. For each object class, the library stores its 3D CAD geometry, physical dimensions, and admissible affordances (\ie, $(A^p, A^s, A^g)$). Each physical object is tagged with a unique ArUco marker to support rapid identification and 6D pose estimation.
While the current real-world implementation uses a precomputed model library for efficient and reliable deployment, this assumption is not inherent to the proposed \ac{cga} representation. For previously unseen objects, the required node geometry and affordance attributes could be instantiated from reconstructed object meshes obtained through object- or scene-level reconstruction pipelines \cite{Meshformer,sf3d,zhang2025open,ni2024phyrecon}, primitive fitting, or category-level templates inferred from vision-language models.
Given RGB-D observations, the perception module runs two sub-modules in parallel:
\begin{itemize}[leftmargin=*]
\item \textbf{Object Alignment (\cref{fig:setup}(a)):} The system detects ArUco markers to recover object identities and estimate their 6D poses. For rigid objects, nodes are instantiated using geometries retrieved from the model library.
\item \textbf{Parsing of Edge Relations and Status (\cref{fig:setup}(b)):} In parallel, a YOLOv8 detector produces object bounding boxes. These detections are used as visual prompts to a \ac{vlm}, which infers high-level properties that are not directly observable from markers, including i)~spatial relations among entities (\eg, containment and support), and ii)~the states of articulated objects (\eg, $a^c=\texttt{opened}$ \vs $\texttt{closed}$). We set the temperature to 0 and apply majority voting over $N=10$ queries to reduce the uncertainty of \ac{vlm} inference.
\end{itemize}

Finally, we fuse the two sub-modules to populate the edge set $E$. For each semantic relation proposed by the \ac{vlm}, we verify geometric consistency using the estimated poses. Admissible support relations $s^+_{p,c}$ are instantiated only when the relative pose satisfies the stability condition in \cref{eqn:support}. The resulting grounded graph $cg^+_{\text{init}}$ is then passed to the planner.

\subsubsection{Case Studies}
We design three real-world case studies to evaluate G-TAMP's practical effectiveness in batch rearrangement, adaptability to scene changes, and robustness to kinematic constraints.

\textbf{Batch table-to-tray placement (\cref{fig:real-world}(a)):}
This case study provides a quantitative evaluation of G-TAMP in a representative tabletop rearrangement task. Starting from the same initial scene configuration, the robot is instructed to rearrange all tabletop objects into the blue tray. We first conduct 10 independent planning trials, all of which successfully generate feasible manipulation plans, yielding average goal synthesis, planning, and total times of $14.86 \pm 11.53$~s, $19.18 \pm 4.88$~s, and $34.04 \pm 11.97$~s, respectively. 
Five generated manipulation plans are further validated through real-world execution, with rearrangement results shown in \cref{fig:real-world}(a), demonstrating the practical effectiveness of G-TAMP in real-world tabletop rearrangement.

\textbf{Adaptation to incremental scene and task changes (\cref{fig:real-world}(b)):}
This case study evaluates G-TAMP's ability to adapt to incremental task requirements. The robot is instructed to place all tabletop objects into a blue tray. With two initial objects, the system produces a linear pick-and-place sequence; see \cref{fig:real-world}(b)(1). We then place a \emph{penholder} nearby. Given the updated scene, G-TAMP initiates a new planning episode, synthesizes an updated goal graph, and exploits transitive relations to increase packing efficiency by stacking the penholder on a \emph{transparent box}, which still satisfies the ``in tray'' objective; see \cref{fig:real-world}(b)(2). Next, we add a \emph{pencil case} that supports a \emph{magic cube}. The planner enforces structural eligibility, prioritizing relocation of the supported item (magic cube) before moving its parent support (pencil case). As tray free space becomes limited, the graph synthesis stage automatically selects an alternative stable placement affordance $a^p$ for the pencil case, reorienting it to fit within the remaining space while maintaining stability; see \cref{fig:real-world}(b)(3). At the final stage, we introduce an additional constraint for the pencil case: ``keep the pencil case lying flat''. In response, graph synthesis automatically updates the goal specification by restricting the pencil case to planar placement affordances, and the graph synthesis stage selects a collision-free, stable pose that satisfies this orientation constraint while preserving the overall ``in tray'' objective; see \cref{fig:real-world}(b)(4). 

\textbf{Resolving kinematic constraints (\cref{fig:real-world}(c)):}
This case study evaluates G-TAMP under transition-level constraints that arise from robot embodiment and clutter. In \cref{fig:real-world}(c)(1), the system synthesizes a feasible goal and finds a plan by first opening the cabinet and then relocating the item. We then introduce objects: a \emph{magic cube} and a \emph{pencil case} are placed near the cabinet, which obstructs the door-opening motion.
G-TAMP detects this violation during motion-feasibility checking and inserts an action that relocates the obstructing object before attempting to reopen the cabinet, after which the task proceeds successfully; see \cref{fig:real-world}(c)(2). We then add a \emph{penholder} and a \emph{transparent box}, which makes the box grasp unreachable due to occlusion. The planner interprets this as a reachability failure and invokes the swap mechanism to clear the obstruction; see \cref{fig:real-world}(c)(3). Overall, this experiment shows that G-TAMP closes the loop between perception and planning by revising action sequences under kinematic constraints, rather than failing or requiring human intervention.

Together, these case studies demonstrate closed-loop operation from perception to action. By unifying symbolic task logic and geometric constraints within the \ac{cga} representation, G-TAMP adapts to incremental scene changes, optimizes spatial layouts in highly confined spaces, and resolves robot-level kinematic conflicts during planning before physical execution.

\subsection{Discussion}\label{sec:discussion}

\textbf{Why does a graph-based scene representation improve planning efficiency?}
G-TAMP's efficiency gains stem primarily from hierarchical decomposition and structured pruning enabled by \ac{cga}. Although predicate-based states can be interpreted as graphs, conventional sampling-based planners do not necessarily exploit their topology to resolve coupled constraints, such as subtree stability and reachability. Consequently, locally feasible configurations may require repeated sampling and backtracking when global constraints are evaluated. In addition, G-TAMP explicitly exploits graph topology to decompose geometric optimization into lower-dimensional parent–child subproblems and prune infeasible structures. GED further reduces the effective search space by providing an informative action skeleton, consistent with the role of landmarks in classical task planning~\cite{richter2008landmarks}. The efficiency gain therefore stems not merely from representing relations as a graph, but from actively exploiting its hierarchy to couple discrete search with continuous feasibility reasoning.

\begin{figure}[t!]
    \centering
    \includegraphics[width=\linewidth]{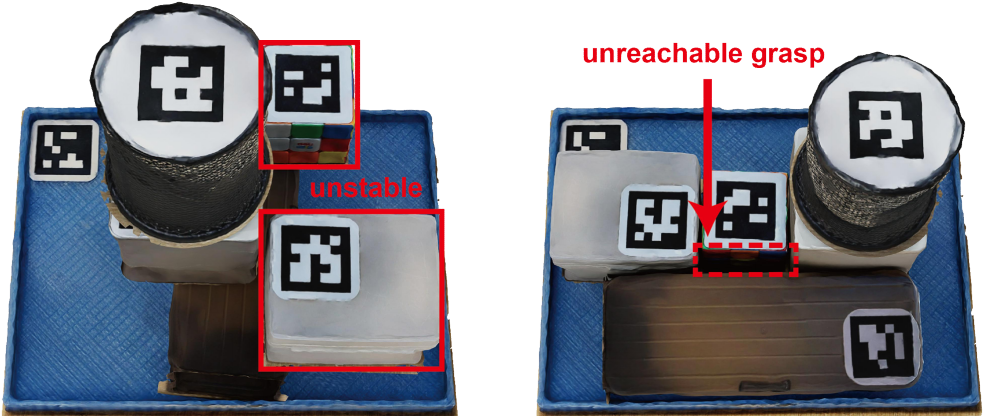}
    \caption{\textbf{Failure cases of VLM-based TAMP planning (same task as \cref{fig:real-world}(b)(4)).}
    (a)~The model ignores support-related physical constraints and generates a stacking configuration that is unstable.
    (b)~Although the model satisfies the semantic objective, it produces an overly crowded arrangement that renders grasp poses unreachable.}
    \label{fig:disc_vlm}
    \vspace{-18pt}
\end{figure}

\textbf{Can LLM/VLM-based planning achieve similar results?}
We also evaluate whether \acp{vlm} can serve as end-to-end planners for our real-world tasks. While \acp{vlm} exhibit strong commonsense reasoning and can translate abstract instructions into plausible task objectives or subgoals without handcrafted predicates, we find a persistent gap between \emph{semantic plausibility} and \emph{physical/kinematic feasibility}. As shown in \cref{fig:disc_vlm}, we observe two representative failure modes in the tested examples. First, one possible explanation is that autoregressive generation represents continuous geometric relations only coarsely: the model effectively discretizes continuous 6D geometry into coarse categories, which can produce unstable support configurations that violate gravity-driven stability (\cref{fig:disc_vlm}(a)). Second, \acp{vlm} lack an embodied model of the robot, and therefore do not reliably anticipate reachability, swept-volume collisions, or narrow passages. Consequently, they may generate semantically correct plans (\eg, ``pack all items into the box'') that nonetheless place objects in overconstrained arrangements, rendering target grasps unreachable or collision-prone (\cref{fig:disc_vlm}(b)). Moreover, autoregressive rollouts are susceptible to drift in long-horizon tasks, where early constraints may be implicitly violated as context evolves~\cite{wang2024llm3}. These observations motivate the design of G-TAMP: we exploit the \ac{vlm} where it is strongest (semantic parsing and relational inference), while delegating physical validity and kinematic feasibility to structured optimization and verification within the graph-based planner.

\textbf{Completeness and optimality.}
G-TAMP does not provide formal guarantees of probabilistic completeness or global optimality. Under appropriate exploration and sampling assumptions, GA-based topology search and CMA-ES-based parameter optimization can provide stochastic coverage of their respective search spaces. At the task level, when feasible swap locations are available and the corresponding relocation motions are feasible, the planner can employ a conservative rearrangement strategy by temporarily relocating obstructing objects before restoring them or placing them at their target locations. However, the nonconvexity of IK and trajectory optimization, together with finite iteration and timeout budgets, may prevent the planner from identifying a feasible solution even when one exists.

Similarly, the minimum-cost GED path provides an initial action skeleton rather than an execution-cost-optimal manipulation plan. Graph edit costs do not explicitly account for grasp difficulty, trajectory length, collision clearance, or execution risk. Through motion-feasibility reasoning and auxiliary-action insertion, G-TAMP can generate executable plans beyond the minimum-edit-cost skeleton. When appropriate task-specific execution costs are available, they can be incorporated into the forward search to prioritize candidate actions or rank alternative feasible plans, including those involving additional buffer moves but offering lower execution costs.

\section{Conclusion}\label{sec:conclusion}
In this article, we presented G-TAMP, a task and motion planning framework that bridges symbolic reasoning and geometric feasibility through augmented contact graphs. G-TAMP synthesizes physically feasible goal configurations using hybrid evolutionary optimization and derives executable task and motion plans through graph-edit-based action extraction, constraint-aware sequencing, and motion-level feedback.

Experiments demonstrate the benefits of graph-based planning across three aspects: improved empirical scaling over the evaluated sampling-based baselines, effective reasoning over coupled constraints such as recursive structural stability and nested containment, and successful integration with VLM-based perception for real-world rearrangement. These results highlight the effectiveness of unifying semantic, geometric, and robot-level reasoning on a common scene representation.

Future work will extend the current graph-transition and feasibility models to contact-rich, non-prehensile manipulation and develop probabilistic scene-graph representations for planning under partial observability. These extensions would broaden the range of actions and uncertainties that can be represented within the proposed framework.

\appendix
\ifnum\value{section}=0\relax
  \section*{Appendix}
  \addcontentsline{toc}{section}{Appendix}
  \renewcommand{\thesubsection}{\Alph{subsection}}
\fi
\label{app:supplementary}

\subsection{Implementation Details}
\label{app:implementation}

\subsubsection{Motion generation and collision checking}
Collision-aware IK and trajectory planning use cuRobo~\cite{curobo}. The gradient-based IK solver is limited to 100 iterations, and trajectory planning has a timeout of 3~s. cuRobo's sphere-based robot model is used for robot-object collision checking during action grounding and obstruction identification. FCL~\cite{pan2012fcl} performs scene-level geometric collision checking during goal-configuration sampling.

For transport operations that preserve the support orientation of an object and its descendants, the motion generator imposes additional end-effector orientation constraints, such as maintaining vertical consistency during transit. These constraints complement the local and subtree-level stability checks under the planner's quasi-static model.

\subsubsection{Temporary placements and obstruction handling}
The implementation tests manually specified temporary placement regions, such as unoccupied tabletop areas or designated floor regions, in a predefined order. It selects the first candidate that passes the placement and retrieval feasibility checks in \cref{sec:planning:conflicts}. Before inserting an auxiliary relocation, the planner attempts to advance an existing action that removes the obstruction when precedence constraints permit.

\begin{figure*}[!t]
\centering
\includegraphics[width=0.9\textwidth]{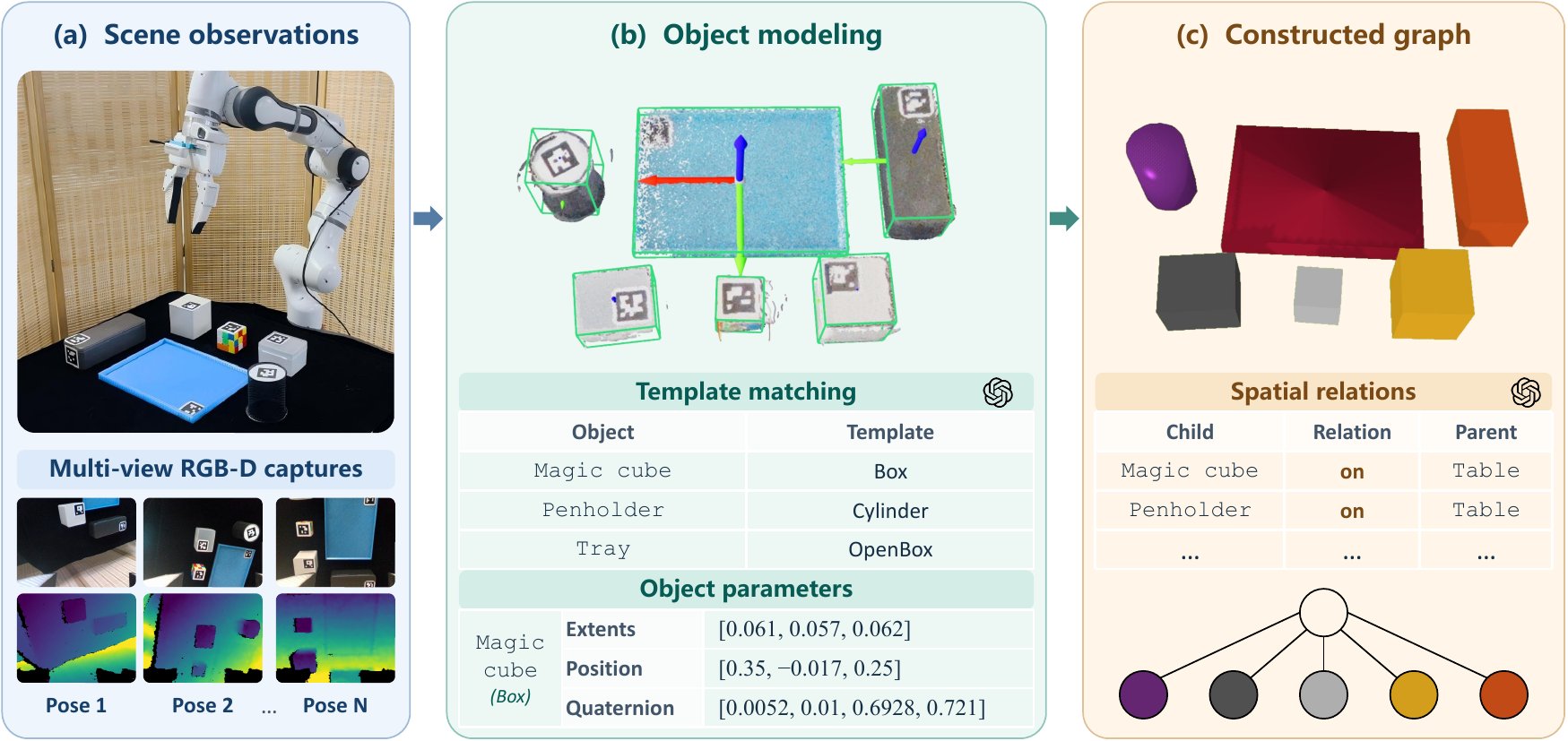}
\caption{\textbf{An example of graph construction from RGB-D observations.} (a) Multi-view RGB-D observations are fused to reconstruct a point cloud of the tabletop scene. (b) A VLM matches each object instance to a category-level template. The template parameters and object pose are then estimated from the corresponding segmented point cloud. (c) The VLM infers spatial relations among object instances, which are verified for geometric consistency before being instantiated as graph edges.}
\label{fig:app_perception_graph}
\end{figure*}

\subsection{Perception-Based Graph Construction}
\label{app:perception_interface}

The augmented contact graph can accommodate inputs from different perception pipelines. In our real-world experiments, we use CAD models to provide reliable object geometry, allowing us to focus on evaluating G-TAMP's planning performance. \cref{fig:app_perception_graph} illustrates graph construction directly from raw RGB-D observations without object-specific CAD models.

\subsubsection{Object modeling and node instantiation}
Object instances can be detected and segmented using Grounding DINO~\cite{groundingdino} and SAM~2~\cite{sam2}, respectively. A VLM matches each instance to a category-level template, such as a box, cylinder, or open container. The template parameters and object pose are then estimated from the corresponding segmented point cloud, for example through oriented bounding-box fitting. Nodes inherit template-defined affordances, with instance-specific filtering and externally generated grasp candidates, stable poses, and support regions as described in \cref{sec:representation:assumptions}.

\subsubsection{Semantic parsing and edge construction}
Detected bounding boxes and unique instance identifiers are overlaid on the RGB image, which is then provided to the VLM along with a prompt specifying the output format. The VLM predicts spatial relations and object states as structured tuples, such as $\langle\texttt{penholder},\texttt{on},\texttt{table}\rangle$ and $\langle\texttt{cabinet},\texttt{closed}\rangle$, respectively. The inferred relations are verified for geometric consistency before establishing the corresponding graph edges, as described in \cref{sec:experiments:exp3}.

\subsection{Additional Ablation Studies}
\label{app:ablations}

\subsubsection{Goal synthesis components}
To assess the contributions of structure-level memoization and continuous parameter optimization to goal synthesis efficiency, we compare G-TAMP with two variants.
\textit{G-TAMP w/o Memo} disables structure-level memoization.
\textit{G-TAMP w/ Grad. Opt.} replaces G-TAMP's CMA-ES-based optimization module with the gradient-based method and objective function of Jiao et al.~\cite{jiao2022sequential}.
Their original goal synthesis algorithm, with the same implementation-level optimizations as G-TAMP, serves as an additional baseline.
We evaluate all four methods on three challenging scenarios (S2, S3, and S5) from Experiment~2, each involving multi-object placement within a shared, limited space.

\begin{table}[!ht]
\centering
\caption{\textbf{Goal synthesis time (s)} in Experiment~2 (S2, S3, S5).}
\label{tab:app_goal_synthesis}
\small
\renewcommand{\arraystretch}{1.15}
\begin{tabular*}{0.95\columnwidth}{@{\extracolsep{\fill}}lccc@{}}
\toprule
\multirow{2}{*}{Method} & \multicolumn{3}{c}{Scenario} \\
\cmidrule(lr){2-4}
& S2 & S3 & S5 \\
\midrule
\textbf{G-TAMP}
& \makecell[c]{$34.09$\\[-1pt]{\footnotesize $\pm25.67$}}
& \makecell[c]{$20.88$\\[-1pt]{\footnotesize $\pm14.43$}}
& \makecell[c]{$247.14$\\[-1pt]{\footnotesize $\pm90.11$}} \\
\addlinespace[3pt]
G-TAMP w/o Memo
& \makecell[c]{$45.84$\\[-1pt]{\footnotesize $\pm22.47$}}
& \makecell[c]{$27.71$\\[-1pt]{\footnotesize $\pm33.98$}}
& \makecell[c]{$371.04$\\[-1pt]{\footnotesize $\pm160.51$}} \\
\addlinespace[3pt]
G-TAMP w/ Grad. Opt.
& \makecell[c]{$39.29$\\[-1pt]{\footnotesize $\pm26.77$}}
& \makecell[c]{$28.21$\\[-1pt]{\footnotesize $\pm21.14$}}
& \makecell[c]{$226.83^{*}$\\[-1pt]{\footnotesize $\pm60.29$}} \\
\midrule
Jiao et al.~\cite{jiao2022sequential}$^{\dagger}$
& \makecell[c]{$54.09$\\[-1pt]{\footnotesize $\pm39.25$}}
& \makecell[c]{$38.98$\\[-1pt]{\footnotesize $\pm35.26$}}
& \makecell[c]{$346.15$\\[-1pt]{\footnotesize $\pm125.69$}} \\
\bottomrule
\end{tabular*}
\par\smallskip
\begin{minipage}{0.95\columnwidth}
\footnotesize
Each setting uses 10 trials. Each cell shows the mean above and $\pm$ standard deviation below. $\dagger$~The baseline uses the same implementation refinements as G-TAMP while preserving the original algorithm. $*$~Statistics are computed over the four trials that successfully completed goal synthesis within the generation limit.
\end{minipage}
\end{table}

As shown in Table~\ref{tab:app_goal_synthesis}, disabling memoization increases mean synthesis time in all three scenarios. The largest increase occurs in S5, from 247.14~s to 371.04~s. Replacing G-TAMP's continuous optimization module with the gradient-based alternative increases mean synthesis time in S2 and S3. In S5, the gradient-based variant completes goal synthesis in only 4 of 10 trials, so its lower mean of 226.83~s reflects only those successes. G-TAMP also achieves shorter mean synthesis times than the baseline of Jiao et al.~\cite{jiao2022sequential} in all three scenarios.

\subsubsection{Transitive stability reasoning}
We compare G-TAMP with and without transitive stability reasoning (TSR) on the multi-level stacking task in Experiment~1 (Task~2). For each object count, we run 30 independent trials per method with one planning attempt per trial. The main timing evaluation instead collects 30 successful solutions, allowing restarts within the stated limits.

\begin{table}[!ht]
\centering
\caption{\textbf{Transitive stability ablation} on Task~2 of Experiment~1.}
\label{tab:app_tsr}
\small
\setlength{\tabcolsep}{3pt}
\renewcommand{\arraystretch}{1.15}
\begin{tabular*}{0.95\columnwidth}{@{\extracolsep{\fill}}ccccc@{}}
\toprule
\multirow{2}{*}{Objects} & \multicolumn{2}{c}{G-TAMP} & \multicolumn{2}{c}{G-TAMP w/o TSR} \\
\cmidrule(lr){2-3}\cmidrule(lr){4-5}
& Time (s) & SR & Time (s) & SR \\
\midrule
2 & $0.43\pm0.08$ & 100\% & $0.33\pm0.03$ & 100\% \\
4 & $2.18\pm0.65$ & 100\% & $1.11\pm0.05$ & 96.7\% \\
6 & $4.36\pm1.81$ & 100\% & $2.16\pm0.06$ & 90.0\% \\
8 & $10.59\pm4.65$ & 100\% & $3.83\pm0.23$ & 23.3\% \\
10 & $18.98\pm10.17$ & 100\% & $6.52\pm1.59$ & 13.3\% \\
\bottomrule
\end{tabular*}
\par\smallskip
\begin{minipage}{0.95\columnwidth}
\footnotesize
Times are mean $\pm$ standard deviation. SR denotes planning success rate.
\end{minipage}
\end{table}

Table~\ref{tab:app_tsr} shows that disabling TSR reduces mean planning time at every object count. With eight and ten objects, however, G-TAMP w/o TSR succeeds in only 23.3\% and 13.3\% of trials, respectively. G-TAMP succeeds in all trials across all object counts. The gap highlights the importance of checking the stability of entire supported subtrees as stacks grow more complex.

\subsubsection{Planning-stage transitive containment reasoning}
We evaluate transitive containment reasoning (TCR) in Scenarios~2 and~3 of Experiment~2, the only scenarios in which the open or closed state of an articulated container determines access to its contents. Following Evaluation~2 (\cref{tab:evaluation2}), we perform ten planning runs per method and scenario using the same fixed goal graphs synthesized with TCR enabled. \textit{G-TAMP w/o TCR} disables TCR only during planning while retaining all other feasibility checks, including kinematic reachability. Reported planning times exclude goal synthesis.

\begin{table}[!ht]
\centering
\caption{\textbf{Planning-stage TCR ablation} in Experiment~2 (S2, S3).}
\label{tab:app_tcr}
\small
\setlength{\tabcolsep}{3pt}
\renewcommand{\arraystretch}{1.15}
\begin{tabular*}{0.95\columnwidth}{@{\extracolsep{\fill}}clccc@{}}
\toprule
Scenario & Method & Time (s) & Length & SR \\
\midrule
\multirow{2}{*}{S2} & G-TAMP & 49.50 & 17.4 & 10/10 \\
& G-TAMP w/o TCR & 61.35 & 17.2 & 10/10 \\
\midrule[0.35pt]
\multirow{2}{*}{S3} & G-TAMP & 48.10 & 25.8 & 10/10 \\
& G-TAMP w/o TCR & 89.32 & 26.6 & 10/10 \\
\bottomrule
\end{tabular*}
\par\smallskip
\begin{minipage}{0.95\columnwidth}
\footnotesize
Time and plan length are averages. SR reports successful trials out of ten. G-TAMP results are from \cref{tab:evaluation2}.
\end{minipage}
\end{table}

Disabling TCR increases mean planning time from 49.50 to 61.35~s in S2 and from 48.10 to 89.32~s in S3 (Table~\ref{tab:app_tcr}). Both methods succeed in all ten trials per scenario and produce plans of similar average length.

\subsubsection{Auxiliary-action insertion}
We investigate the role of auxiliary-action insertion through four household \mbox{scenarios} (S1--S4) from Experiment~2, covering occlusion, placement conflicts, swept-volume collisions, and reachability constraints. With all hierarchical feasibility checks retained, disabling auxiliary-action insertion results in planning failure in every evaluated trial.

A representative example occurs in Scenario~3, where a chair obstructs the swept volume of a drawer-opening motion. Since the chair occupies the same position in the initial and goal scenes, its temporary relocation is absent from the initial GED-derived action skeleton. G-TAMP detects this obstruction during feasibility checking and inserts the required relocation before opening the drawer.

\bibliographystyle{ieeetr}
\bibliography{reference}

\begin{thebibliography}{10}

\bibitem{garrett2020integrated}
C.~R. Garrett, R.~Chitnis, R.~Holladay, B.~Kim, T.~Silver, L.~P. Kaelbling, and
  T.~Lozano-P{\'e}rez, ``Integrated task and motion planning,'' {\em Annual
  Review of Control, Robotics, and Autonomous Systems}, 2021.

\bibitem{brohan2023can}
A.~Brohan, Y.~Chebotar, C.~Finn, K.~Hausman, A.~Herzog, D.~Ho, J.~Ibarz,
  A.~Irpan, E.~Jang, R.~Julian, {\em et~al.}, ``Do as i can, not as i say:
  Grounding language in robotic affordances,'' in {\em Conference on robot
  learning}, pp.~287--318, Pmlr, 2023.

\bibitem{han2024interpret}
M.~Han, Y.~Zhu, S.-C. Zhu, Y.~N. Wu, and Y.~Zhu, ``Interpret: Interactive
  predicate learning from language feedback for generalizable task planning,''
  in {\em Robotics: Science and Systems (RSS)}, 2024.

\bibitem{zhi2025closed}
P.~Zhi, Z.~Zhang, Y.~Zhao, M.~Han, Z.~Zhang, Z.~Li, Z.~Jiao, B.~Jia, and
  S.~Huang, ``Closed-loop open-vocabulary mobile manipulation with gpt-4v,'' in
  {\em ICRA}, 2025.

\bibitem{garrett2020pddlstream}
C.~R. Garrett, T.~Lozano-P{\'e}rez, and L.~P. Kaelbling, ``Pddlstream:
  Integrating symbolic planners and blackbox samplers via optimistic adaptive
  planning,'' in {\em Proceedings of International Conference on Automated
  Planning and Scheduling (ICAPS)}, 2020.

\bibitem{khodeir2023learning}
M.~Khodeir, B.~Agro, and F.~Shkurti, ``Learning to search in task and motion
  planning with streams,'' {\em IEEE RA-L}, vol.~8, no.~4, pp.~1983--1990,
  2023.

\bibitem{srivastava2014combined}
S.~Srivastava, E.~Fang, L.~Riano, R.~Chitnis, S.~Russell, and P.~Abbeel,
  ``Combined task and motion planning through an extensible planner-independent
  interface layer,'' in {\em ICRA}, 2014.

\bibitem{toussaint2018differentiable}
M.~Toussaint, K.~Allen, K.~A. Smith, and J.~B. Tenenbaum, ``Differentiable
  physics and stable modes for tool-use and manipulation planning,'' in {\em
  Robotics: Science and Systems (RSS)}, 2018.

\bibitem{wang2024llm3}
S.~Wang, M.~Han, Z.~Jiao, Z.~Zhang, Y.~N. Wu, S.-C. Zhu, and H.~Liu, ``Llm3:
  Large language model-based task and motion planning with motion failure
  reasoning,'' in {\em IROS}, pp.~12086--12092, IEEE, 2024.

\bibitem{jiao2021consolidated}
Z.~Jiao, Z.~Zhang, X.~Jiang, D.~Han, S.-C. Zhu, Y.~Zhu, and H.~Liu,
  ``Consolidating kinematic models to promote coordinated mobile
  manipulations,'' in {\em IROS}, 2021.

\bibitem{xu2021deep}
D.~Xu, A.~Mandlekar, R.~Mart{\'\i}n-Mart{\'\i}n, Y.~Zhu, S.~Savarese, and
  L.~Fei-Fei, ``Deep affordance foresight: Planning through what can be done in
  the future,'' in {\em ICRA}, 2021.

\bibitem{curtis2022long}
A.~Curtis, X.~Fang, L.~P. Kaelbling, T.~Lozano-P{\'e}rez, and C.~R. Garrett,
  ``Long-horizon manipulation of unknown objects via task and motion planning
  with estimated affordances,'' in {\em ICRA}, 2022.

\bibitem{cheng2024nodtamp}
S.~Cheng, C.~R. Garrett, A.~Mandlekar, and D.~Xu, ``{NOD}-{TAMP}: Generalizable
  long-horizon planning with neural object descriptors,'' in {\em Conference on
  Robot Learning (CoRL)}, 2024.

\bibitem{fang2024dimsam}
X.~Fang, C.~R. Garrett, C.~Eppner, T.~Lozano-P{\'e}rez, L.~P. Kaelbling, and
  D.~Fox, ``Dimsam: Diffusion models as samplers for task and motion planning
  under partial observability,'' in {\em IROS}, 2024.

\bibitem{armeni20193d}
I.~Armeni, Z.-Y. He, J.~Gwak, A.~R. Zamir, M.~Fischer, J.~Malik, and
  S.~Savarese, ``3d scene graph: A structure for unified semantics, 3d space,
  and camera,'' in {\em IEEE International Conference on Computer Vision
  (ICCV)}, 2019.

\bibitem{rosinol2021kimera}
A.~Rosinol, A.~Violette, M.~Abate, N.~Hughes, Y.~Chang, J.~Shi, A.~Gupta, and
  L.~Carlone, ``Kimera: from slam to spatial perception with 3d dynamic scene
  graphs,'' {\em IJRR}, vol.~40, no.~12-14, pp.~1510--1546, 2021.

\bibitem{han2022scene}
M.~Han, Z.~Zhang, Z.~Jiao, X.~Xie, Y.~Zhu, S.-C. Zhu, and H.~Liu, ``Scene
  reconstruction with functional objects for robot autonomy,'' {\em
  International Journal of Computer Vision (IJCV)}, vol.~130, no.~12,
  pp.~2940--2961, 2022.

\bibitem{wu2023incremental}
S.-C. Wu, K.~Tateno, N.~Navab, and F.~Tombari, ``Incremental 3d semantic scene
  graph prediction from rgb sequences,'' in {\em IEEE Conference on Computer
  Vision and Pattern Recognition (CVPR)}, 2023.

\bibitem{hughes2024foundations}
N.~Hughes, Y.~Chang, S.~Hu, R.~Talak, R.~Abdulhai, J.~Strader, and L.~Carlone,
  ``Foundations of spatial perception for robotics: Hierarchical
  representations and real-time systems,'' {\em IJRR}, vol.~43, no.~10,
  pp.~1457--1505, 2024.

\bibitem{rotondi2026scenegraphs}
D.~Rotondi, F.~Argenziano, S.~Koch, N.~Hughes, M.~B{\"u}chner, J.~Wald, L.~R.
  Schmid, D.~Nardi, A.~Valada, L.~Paull, F.~Tombari, L.~Carlone, and K.~O.
  Arras, ``3d scene graphs: Open challenges and future directions,'' {\em
  Annual Review of Control, Robotics, and Autonomous Systems}, vol.~10, 2026.

\bibitem{yin2024sg}
H.~Yin, X.~Xu, Z.~Wu, J.~Zhou, and J.~Lu, ``Sg-nav: Online 3d scene graph
  prompting for llm-based zero-shot object navigation,'' in {\em Advances in
  Neural Information Processing Systems (NeurIPS)}, vol.~37, pp.~5285--5307,
  2024.

\bibitem{patel2025hierarchical}
A.~Patel, M.~A. Saucedo, N.~Stathoulopoulos, V.~N. Sankaranarayanan,
  I.~Tevetzidis, C.~Kanellakis, and G.~Nikolakopoulos, ``A hierarchical
  graph-based terrain-aware autonomous navigation approach for complementary
  multimodal ground-aerial exploration,'' in {\em ICRA}, IEEE, 2025.

\bibitem{agia2022taskography}
C.~Agia, K.~M. Jatavallabhula, M.~Khodeir, O.~Miksik, V.~Vineet, M.~Mukadam,
  L.~Paull, and F.~Shkurti, ``Taskography: Evaluating robot task planning over
  large 3d scene graphs,'' in {\em Conference on Robot Learning (CoRL)}, 2022.

\bibitem{jiao2022sequential}
Z.~Jiao, Y.~Niu, Z.~Zhang, S.-C. Zhu, Y.~Zhu, and H.~Liu, ``Sequential
  manipulation planning on scene graph,'' in {\em IROS}, pp.~8203--8210, IEEE,
  2022.

\bibitem{gu2024conceptgraphs}
Q.~Gu, A.~Kuwajerwala, S.~Morin, K.~M. Jatavallabhula, B.~Sen, A.~Agarwal,
  C.~Rivera, W.~Paul, K.~Ellis, R.~Chellappa, {\em et~al.}, ``Conceptgraphs:
  Open-vocabulary 3d scene graphs for perception and planning,'' in {\em ICRA},
  pp.~5021--5028, IEEE, 2024.

\bibitem{herzog2025domain}
J.~Herzog, J.~Liu, and Y.~Wang, ``Domain-conditioned scene graphs for
  state-grounded task planning,'' in {\em IROS}, 2025.

\bibitem{yan2025dynamic}
Z.~Yan, S.~Li, Z.~Wang, L.~Wu, H.~Wang, J.~Zhu, L.~Chen, and J.~Liu, ``Dynamic
  open-vocabulary 3d scene graphs for long-term language-guided mobile
  manipulation,'' {\em IEEE RA-L}, 2025.

\bibitem{jiao2025integration}
Z.~Jiao, Y.~Niu, Z.~Zhang, Y.~Wu, Y.~Su, Y.~Zhu, H.~Liu, and S.-C. Zhu,
  ``Integration of robot and scene kinematics for sequential mobile
  manipulation planning,'' {\em IEEE T-RO}, 2025.

\bibitem{mcdermott1998pddl}
D.~McDermott, M.~Ghallab, A.~Howe, C.~Knoblock, A.~Ram, M.~Veloso, D.~Weld, and
  D.~Wilkins, ``Pddl-the planning domain definition language,'' {\em Technical
  Report}, 1998.

\bibitem{nau2003shop2}
D.~S. Nau, T.-C. Au, O.~Ilghami, U.~Kuter, J.~W. Murdock, D.~Wu, and F.~Yaman,
  ``Shop2: An htn planning system,'' {\em Journal of Artificial Intelligence
  Research}, vol.~20, pp.~379--404, 2003.

\bibitem{sanner2010relational}
S.~Sanner, ``Relational dynamic influence diagram language (rddl): Language
  description,'' {\em Australian National University}, 2010.

\bibitem{colledanchise2018behavior}
M.~Colledanchise and P.~{\"O}gren, {\em Behavior trees in robotics and AI: An
  introduction}.
\newblock CRC Press, 2018.

\bibitem{helmert2006fast}
M.~Helmert, ``The fast downward planning system,'' {\em Journal of Artificial
  Intelligence Research}, vol.~26, pp.~191--246, 2006.

\bibitem{de2008z3}
L.~De~Moura and N.~Bj{\o}rner, ``Z3: An efficient smt solver,'' in {\em
  Proceedings of International Conference on Tools and Algorithms for the
  Construction and Analysis of Systems (TACAS)}, pp.~337--340, Springer, 2008.

\bibitem{karpas2020automated}
E.~Karpas and D.~Magazzeni, ``Automated planning for robotics,'' {\em Annual
  Review of Control, Robotics, and Autonomous Systems}, vol.~3, pp.~417--439,
  2020.

\bibitem{kaelbling2011hierarchical}
L.~P. Kaelbling and T.~Lozano-P{\'e}rez, ``Hierarchical task and motion
  planning in the now,'' in {\em ICRA}, 2011.

\bibitem{lozano2014constraint}
T.~Lozano-P{\'e}rez and L.~P. Kaelbling, ``A constraint-based method for
  solving sequential manipulation planning problems,'' in {\em IROS}, 2014.

\bibitem{dantam2018incremental}
N.~T. Dantam, Z.~K. Kingston, S.~Chaudhuri, and L.~E. Kavraki, ``An incremental
  constraint-based framework for task and motion planning,'' {\em IJRR},
  vol.~37, no.~10, pp.~1134--1151, 2018.

\bibitem{pan2024task}
T.~Pan, R.~Shome, and L.~E. Kavraki, ``Task and motion planning for execution
  in the real,'' {\em IEEE T-RO}, 2024.

\bibitem{hauser2011randomized}
K.~Hauser and V.~Ng-Thow-Hing, ``Randomized multi-modal motion planning for a
  humanoid robot manipulation task,'' {\em IJRR}, vol.~30, no.~6, pp.~678--698,
  2011.

\bibitem{toussaint2015logic}
M.~Toussaint, ``Logic-geometric programming: An optimization-based approach to
  combined task and motion planning.,'' in {\em International Joint Conference
  on Artificial Intelligence (IJCAI)}, 2015.

\bibitem{narita2019panopticfusion}
G.~Narita, T.~Seno, T.~Ishikawa, and Y.~Kaji, ``Panopticfusion: Online
  volumetric semantic mapping at the level of stuff and things,'' in {\em
  IROS}, 2019.

\bibitem{grinvald2019volumetric}
M.~Grinvald, F.~Furrer, T.~Novkovic, J.~J. Chung, C.~Cadena, R.~Siegwart, and
  J.~Nieto, ``Volumetric instance-aware semantic mapping and 3d object
  discovery,'' {\em IEEE RA-L}, vol.~4, no.~3, pp.~3037--3044, 2019.

\bibitem{mccormac2018fusion++}
J.~McCormac, R.~Clark, M.~Bloesch, A.~Davison, and S.~Leutenegger, ``Fusion++:
  Volumetric object-level slam,'' in {\em Proceedings of International
  Conference on 3D Vision (3DV)}, 2018.

\bibitem{yang2019cubeslam}
S.~Yang and S.~Scherer, ``Cubeslam: Monocular 3-d object slam,'' {\em IEEE
  T-RO}, vol.~35, no.~4, pp.~925--938, 2019.

\bibitem{ni2024phyrecon}
J.~Ni, Y.~Chen, B.~Jing, N.~Jiang, B.~Wang, B.~Dai, P.~Li, Y.~Zhu, S.-C. Zhu,
  and S.~Huang, ``Phyrecon: Physically plausible neural scene reconstruction,''
  in {\em Advances in Neural Information Processing Systems (NeurIPS)}, 2024.

\bibitem{gupta2015aligning}
S.~Gupta, P.~Arbel{\'a}ez, R.~Girshick, and J.~Malik, ``Aligning 3d models to
  rgb-d images of cluttered scenes,'' in {\em IEEE Conference on Computer
  Vision and Pattern Recognition (CVPR)}, 2015.

\bibitem{dai2017scannet}
A.~Dai, A.~X. Chang, M.~Savva, M.~Halber, T.~Funkhouser, and M.~Nie{\ss}ner,
  ``Scannet: Richly-annotated 3d reconstructions of indoor scenes,'' in {\em
  IEEE Conference on Computer Vision and Pattern Recognition (CVPR)}, 2017.

\bibitem{chen2019holistic++}
Y.~Chen, S.~Huang, T.~Yuan, S.~Qi, Y.~Zhu, and S.-C. Zhu, ``Holistic++ scene
  understanding: Single-view 3d holistic scene parsing and human pose
  estimation with human-object interaction and physical commonsense,'' in {\em
  IEEE International Conference on Computer Vision (ICCV)}, 2019.

\bibitem{avetisyan2019scan2cad}
A.~Avetisyan, M.~Dahnert, A.~Dai, M.~Savva, A.~X. Chang, and M.~Nie{\ss}ner,
  ``Scan2cad: Learning cad model alignment in rgb-d scans,'' in {\em IEEE
  Conference on Computer Vision and Pattern Recognition (CVPR)}, 2019.

\bibitem{cadena2016past}
C.~Cadena, L.~Carlone, H.~Carrillo, Y.~Latif, D.~Scaramuzza, J.~Neira, I.~Reid,
  and J.~J. Leonard, ``Past, present, and future of simultaneous localization
  and mapping: Toward the robust-perception age,'' {\em IEEE T-RO}, vol.~32,
  no.~6, pp.~1309--1332, 2016.

\bibitem{liu2024manipulability}
X.~Liu, X.~Zhang, S.~Zhang, M.~Yuan, and J.~Yu, ``Manipulability-augmented
  next-best-configuration exploration planner for high-dof manipulators,'' {\em
  IEEE RA-L}, 2024.

\bibitem{mccormac2017semanticfusion}
J.~McCormac, A.~Handa, A.~Davison, and S.~Leutenegger, ``Semanticfusion: Dense
  3d semantic mapping with convolutional neural networks,'' in {\em ICRA},
  2017.

\bibitem{wald2020learning}
J.~Wald, H.~Dhamo, N.~Navab, and F.~Tombari, ``Learning 3d semantic scene
  graphs from 3d indoor reconstructions,'' in {\em IEEE Conference on Computer
  Vision and Pattern Recognition (CVPR)}, 2020.

\bibitem{morlans2024grasp}
C.~P. Morlans, C.~Chen, Y.~Weng, M.~Yi, Y.~Huang, N.~Heppert, L.~Zhou,
  L.~Guibas, and J.~Bohg, ``Ao-grasp: Articulated object grasp generation,'' in
  {\em IROS}, pp.~13096--13103, IEEE, 2024.

\bibitem{deng20213d}
S.~Deng, X.~Xu, C.~Wu, K.~Chen, and K.~Jia, ``3d affordancenet: A benchmark for
  visual object affordance understanding,'' in {\em IEEE Conference on Computer
  Vision and Pattern Recognition (CVPR)}, 2021.

\bibitem{ray2024task}
A.~Ray, C.~Bradley, L.~Carlone, and N.~Roy, ``Task and motion planning in
  hierarchical 3d scene graphs,'' {\em arXiv preprint arXiv:2403.08094}, 2024.

\bibitem{rana2023sayplan}
K.~Rana, J.~Haviland, S.~Garg, J.~Abou-Chakra, I.~Reid, and N.~Suenderhauf,
  ``Sayplan: Grounding large language models using 3d scene graphs for scalable
  robot task planning,'' in {\em Conference on Robot Learning (CoRL)}, 2023.

\bibitem{honerkamp2024language}
D.~Honerkamp, M.~B{\"u}chner, F.~Despinoy, T.~Welschehold, and A.~Valada,
  ``Language-grounded dynamic scene graphs for interactive object search with
  mobile manipulation,'' {\em IEEE RA-L}, 2024.

\bibitem{jiang2025roboexp}
H.~Jiang, B.~Huang, R.~Wu, Z.~Li, S.~Garg, H.~Nayyeri, S.~Wang, and Y.~Li,
  ``Roboexp: Action-conditioned scene graph via interactive exploration for
  robotic manipulation,'' in {\em Conference on Robot Learning (CoRL)}, 2025.

\bibitem{zhao2024large}
Z.~Zhao, W.~S. Lee, and D.~Hsu, ``Large language models as commonsense
  knowledge for large-scale task planning,'' {\em Advances in Neural
  Information Processing Systems (NeurIPS)}, 2024.

\bibitem{kambhampati2024llms}
S.~Kambhampati, K.~Valmeekam, L.~Guan, M.~Verma, K.~Stechly, S.~Bhambri, L.~P.
  Saldyt, and A.~B~Murthy, ``Position: {LLM}s can’t plan, but can help
  planning in {LLM}-modulo frameworks,'' in {\em International Conference on
  Machine Learning (ICML)}, 2024.

\bibitem{han2018complexity}
S.~D. Han, N.~M. Stiffler, A.~Krontiris, K.~E. Bekris, and J.~Yu, ``Complexity
  results and fast methods for optimal tabletop rearrangement with overhand
  grasps,'' {\em The International Journal of Robotics Research}, vol.~37,
  no.~13--14, pp.~1775--1795, 2018.

\bibitem{wang2021uniform}
R.~Wang, K.~Gao, D.~Nakhimovich, J.~Yu, and K.~E. Bekris, ``Uniform object
  rearrangement: From complete monotone primitives to efficient non-monotone
  informed search,'' in {\em ICRA}, pp.~6621--6627, 2021.

\bibitem{wang2022lazy}
R.~Wang, K.~Gao, J.~Yu, and K.~E. Bekris, ``Lazy rearrangement planning in
  confined spaces,'' in {\em Proceedings of International Conference on
  Automated Planning and Scheduling (ICAPS)}, 2022.

\bibitem{gao2023minimizing}
K.~Gao, S.~W. Feng, B.~Huang, and J.~Yu, ``Minimizing running buffers for
  tabletop object rearrangement: Complexity, fast algorithms, and
  applications,'' {\em IJRR}, vol.~42, no.~10, pp.~755--776, 2023.

\bibitem{gao2024orla}
K.~Gao, Zhaxizhuoma, Y.~Ding, S.~Zhang, and J.~Yu, ``{ORLA*}: Mobile
  manipulator-based object rearrangement with lazy {A*},'' in {\em ICRA}, 2025.

\bibitem{hu2025strap}
J.~Hu, J.~Szczekulski, S.~Peddabomma, and H.~I. Christensen, ``Planning for
  tabletop object rearrangement,'' in {\em ICRA}, 2025.

\bibitem{kulshrestha2023structural}
M.~Kulshrestha and A.~H. Qureshi, ``Structural concept learning via graph
  attention for multi-level rearrangement planning,'' in {\em Conference on
  Robot Learning (CoRL)}, 2023.

\bibitem{xu2023optimal}
A.~Xu, K.~Gao, S.~W. Feng, and J.~Yu, ``Optimal and stable multi-layer object
  rearrangement on a tabletop,'' in {\em IROS}, 2023.

\bibitem{wen2024foundationpose}
B.~Wen, W.~Yang, J.~Kautz, and S.~Birchfield, ``Foundationpose: Unified 6d pose
  estimation and tracking of novel objects,'' in {\em IEEE Conference on
  Computer Vision and Pattern Recognition (CVPR)}, 2024.

\bibitem{ait2025learning}
S.~Ait~Bouhsain, R.~Alami, and T.~Sim{\'e}on, ``Learning geometric reasoning
  networks for robot task and motion planning.,'' in {\em International
  Conference on Learning Representations (ICLR)}, 2025.

\bibitem{goldberg1999part}
K.~Goldberg, B.~V. Mirtich, Y.~Zhuang, J.~Craig, B.~R. Carlisle, and J.~Canny,
  ``Part pose statistics: Estimators and experiments,'' {\em IEEE Transactions
  on Robotics and Automation}, vol.~15, no.~5, pp.~849--857, 1999.

\bibitem{graspnet2023}
H.-S. Fang, M.~Gou, C.~Wang, and C.~Lu, ``Robust grasping across diverse sensor
  qualities: The graspnet-1billion dataset,'' {\em IJRR}, vol.~42, no.~12,
  pp.~1094--1103, 2023.

\bibitem{osher2004level}
S.~Osher, R.~Fedkiw, and K.~Piechor, ``Level set methods and dynamic implicit
  surfaces,'' {\em Appl. Mech. Rev.}, vol.~57, no.~3, pp.~B15--B15, 2004.

\bibitem{koza1994genetic}
J.~R. Koza, ``Genetic programming as a means for programming computers by
  natural selection,'' {\em Statistics and Computing}, vol.~4, no.~2,
  pp.~87--112, 1994.

\bibitem{hansen2001completely}
N.~Hansen and A.~Ostermeier, ``Completely derandomized self-adaptation in
  evolution strategies,'' {\em Evolutionary Computation}, vol.~9, no.~2,
  pp.~159--195, 2001.

\bibitem{curobo}
B.~Sundaralingam, S.~K.~S. Hari, A.~Fishman, C.~Garrett, K.~Van~Wyk, V.~Blukis,
  A.~Millane, H.~Oleynikova, A.~Handa, F.~Ramos, {\em et~al.}, ``Curobo:
  Parallelized collision-free robot motion generation,'' in {\em ICRA},
  pp.~8112--8119, IEEE, 2023.

\bibitem{Meshformer}
M.~Liu, C.~Zeng, X.~Wei, R.~Shi, L.~Chen, C.~Xu, M.~Zhang, Z.~Wang, X.~Zhang,
  I.~Liu, {\em et~al.}, ``Meshformer: High-quality mesh generation with
  3d-guided reconstruction model,'' in {\em Advances in Neural Information
  Processing Systems (NeurIPS)}, vol.~37, pp.~59314--59341, 2024.

\bibitem{sf3d}
M.~Boss, Z.~Huang, A.~Vasishta, and V.~Jampani, ``Sf3d: Stable fast 3d mesh
  reconstruction with uv-unwrapping and illumination disentanglement,'' in {\em
  IEEE Conference on Computer Vision and Pattern Recognition (CVPR)}, 2025.

\bibitem{zhang2025open}
C.~Zhang, A.~Delitzas, F.~Wang, R.~Zhang, X.~Ji, M.~Pollefeys, and
  F.~Engelmann, ``{Open-Vocabulary Functional 3D Scene Graphs for Real-World
  Indoor Spaces},'' in {\em IEEE Conference on Computer Vision and Pattern
  Recognition (CVPR)}, 2025.

\bibitem{richter2008landmarks}
S.~Richter, M.~Helmert, and M.~Westphal, ``Landmarks revisited.,'' in {\em AAAI
  Conference on Artificial Intelligence (AAAI)}, 2008.

\bibitem{pan2012fcl}
J.~Pan, S.~Chitta, and D.~Manocha, ``Fcl: A general purpose library for
  collision and proximity queries,'' in {\em ICRA}, 2012.

\bibitem{groundingdino}
S.~Liu, Z.~Zeng, T.~Ren, F.~Li, H.~Zhang, J.~Yang, Q.~Jiang, C.~Li, J.~Yang,
  H.~Su, {\em et~al.}, ``Grounding dino: Marrying dino with grounded
  pre-training for open-set object detection,'' in {\em European Conference on
  Computer Vision (ECCV)}, pp.~38--55, Springer, 2024.

\bibitem{sam2}
N.~Ravi, V.~Gabeur, Y.-T. Hu, R.~Hu, C.~Ryali, T.~Ma, H.~Khedr, R.~R{\"a}dle,
  C.~Rolland, L.~Gustafson, {\em et~al.}, ``Sam 2: Segment anything in images
  and videos,'' in {\em International Conference on Learning Representations
  (ICLR)}, vol.~2025, pp.~28085--28128, 2025.

\end{thebibliography}

\end{document}